\pdfoutput=1
\documentclass[11pt]{article}
\usepackage[T1]{fontenc}
\usepackage{lmodern}
\usepackage{microtype}
\usepackage[top=1in,bottom=1in,left=1in,right=1in]{geometry}
\usepackage{indentfirst}
\usepackage{amsthm,amsmath,amsfonts,amssymb}
\usepackage[round,authoryear]{natbib}
\usepackage{authblk}
\usepackage{setspace}
\usepackage{booktabs,longtable}
\usepackage{array}
\usepackage{graphicx}
\usepackage{enumitem}
\setlist{itemsep=2pt,topsep=4pt,parsep=1pt}
\usepackage[font={small,stretch=1.12},labelfont=bf,skip=6pt]{caption}
\usepackage{subcaption}
\usepackage{placeins}
\usepackage{xcolor}
\definecolor{linkblue}{RGB}{0,32,128}
\usepackage[colorlinks=true,linkcolor=linkblue,citecolor=linkblue,urlcolor=linkblue]{hyperref}

\renewcommand{\le}{\leqslant}

\renewcommand{\ge}{\geqslant}

\AtBeginDocument{%
  \setlength{\abovedisplayskip}{10pt plus 3pt minus 3pt}%
  \setlength{\belowdisplayskip}{10pt plus 3pt minus 3pt}%
  \setlength{\abovedisplayshortskip}{6pt plus 2pt minus 2pt}%
  \setlength{\belowdisplayshortskip}{8pt plus 2pt minus 2pt}%
}

\newtheoremstyle{mathplain}%
  {10pt plus 3pt minus 2pt}%
  {10pt plus 3pt minus 2pt}%
  {\itshape}%
  {}%
  {\bfseries}%
  {.}%
  {0.5em}%
  {}

\newtheoremstyle{mathdef}%
  {10pt plus 3pt minus 2pt}%
  {10pt plus 3pt minus 2pt}%
  {\normalfont}%
  {}%
  {\bfseries}%
  {.}%
  {0.5em}%
  {}

\theoremstyle{mathplain}
\newtheorem{theorem}{Theorem}[section]
\newtheorem{lemma}[theorem]{Lemma}
\newtheorem{proposition}[theorem]{Proposition}
\newtheorem{corollary}[theorem]{Corollary}

\theoremstyle{mathdef}
\newtheorem{definition}[theorem]{Definition}
\newtheorem{remark}[theorem]{Remark}

\makeatletter
\renewenvironment{proof}[1][\proofname]{\par
  \pushQED{\qed}%
  \normalfont \topsep8\p@\@plus3\p@\@minus2\p@\relax
  \trivlist
  \item[\hskip\labelsep\bfseries #1\@addpunct{.}]\ignorespaces
}{%
  \popQED\endtrivlist\@endpefalse
}
\makeatother

\newcommand{\R}{\mathbb{R}}
\newcommand{\N}{\mathbb{N}}
\newcommand{\T}{\boldsymbol{T}}
\newcommand{\F}{\boldsymbol{\mathcal{F}}}
\newcommand{\X}{\boldsymbol{X}}
\newcommand{\Y}{\boldsymbol{Y}}
\newcommand{\Z}{\boldsymbol{Z}}
\newcommand{\W}{\boldsymbol{W}}
\newcommand{\I}{\boldsymbol{I}}
\newcommand{\zero}{\boldsymbol{0}}
\newcommand{\one}{\boldsymbol{1}}
\newcommand{\norm}[1]{\left\|#1\right\|}

\newcommand{\flt}{(\text{flt})}

\newcommand{\coloneqq}{\mathrel{:=}}

\newcommand{\diag}{\operatorname{diag}}

\newcolumntype{R}[1]{>{\raggedright\arraybackslash}p{#1}}

\allowdisplaybreaks[4]

\begin{document}

\title{\vspace{-2.0em}\bfseries Preserving Regularity in Finite-Precision\\Transformer Approximation}

\author[1,2]{Yuling Jiao}
\author[3,4]{Huazhen Lin}
\author[1]{Yuchen Luo}
\author[5]{Wei Shao}
\author[1]{Jerry Zhijian Yang}

\affil[1]{School of Mathematics and Statistics, Wuhan University}
\affil[2]{School of Artificial Intelligence, Wuhan University}
\affil[3]{Center of Statistical Research and School of Statistics, Southwestern University of Finance and Economics}
\affil[4]{New Cornerstone Science Laboratory, Chengdu}
\affil[5]{Huawei Technologies Ltd.}

\date{}

\maketitle
\vspace{-1.6em}

\begin{spacing}{1.18}
\begin{abstract}
Quantitative Transformer approximation theory predominantly treats weights as unconstrained real numbers, leaving a gap between theoretical guarantees and the finite-precision representations used in low-bit deployment. Quantization can also increase a model's sensitivity to small input perturbations even when the approximation error remains small. We study whether finite-precision Transformers can simultaneously achieve accurate approximation, controlled storage complexity, and preservation of a prescribed regularity bound.
For $0<\lambda\le 1$, we construct a finite-precision Transformer for matrix-valued targets on $[0,1]^{d\times n}$ whose components satisfy $\|f_{pq}\|_{C^{0,\lambda}}\le L$, while preserving the prescribed componentwise $\ell^1$-H\"older bound $L$. The hidden weights of its underlying feature network take values in $\{0,\pm1,\pm\tfrac12\}$ and are target-independent, while target dependence is confined to the output coefficients.
For $D=dn$, the resulting Transformer achieves uniform error $\varepsilon$ with $\mathcal O(\varepsilon^{-D/\lambda})$ nonzero parameters and a common $\mathcal O(\log(1/\varepsilon))$-bit fixed-point format for all parameters.
For fixed $d$, $n$, $L$, and $\lambda$, the worst-case total storage bound is optimal in $\varepsilon$ up to a $\log(1/\varepsilon)$ factor among fixed-architecture finite-bit parameterizations of this target class.
These guarantees concern parameter storage under exact forward evaluation.
As an application, empirical risk minimization with $m$ samples over a structured finite-precision Transformer class achieves expected squared prediction risk $\mathcal O((\log(em)/m)^{2\lambda/(2\lambda+D)})$ under sub-Gaussian noise, matching the classical H\"older minimax exponent up to a logarithmic factor, and the same rate bound holds when the estimator is constrained to satisfy the prescribed $\ell^1$-H\"older bound.
\end{abstract}
\end{spacing}


\newpage

\section{Introduction}
Transformer architectures underpin modern large language models and many multimodal foundation models, making their approximation capabilities an important subject of theoretical study. Recent results establish explicit depth and parameter bounds for H\"older classes \citep{he2026holderbounds} and Sobolev targets \citep{jiao2026bounds}, together with nonparametric regression guarantees \citep{lai2026standard}. However, these results treat stored parameters as unconstrained real numbers, so architectural complexity alone does not determine the precision or storage needed to achieve a given accuracy. Accurate approximation also does not by itself ensure that the approximant preserves the target's regularity, which controls its sensitivity to input perturbations. This leaves an important question: can standard Transformers simultaneously achieve accurate approximation, controlled parameter storage, and preservation of a prescribed regularity bound under finite-precision parameterization?

Making stored precision explicit requires more than counting parameters. Feedforward approximation theory addresses this issue through quantized weights and encodable parameter classes, which provide finite representations of network parameters \citep{ding2019quantized,guhring2021encodable}. Limited weight precision can itself become the principal constraint on approximation \citep{ou2024regimes}, while bit-complexity analyses relate approximation accuracy to the information required to encode a network \citep{mao2026bitcomplexity}. For standard Transformers approximating H\"older targets, however, a corresponding guarantee that also preserves the prescribed regularity bound remains, to our knowledge, unavailable.

Achieving finite-precision approximation while preserving the prescribed regularity faces two fundamental obstacles.
First, quantizing hidden weights can perturb intermediate representations and propagate errors through subsequent layers \citep{sakr2017analytical,ding2019quantized,frantar2023gptq,baek2026fragility}, complicating the control of both approximation error and output regularity \citep{lin2019defensive}.
Second, parameter discretization can violate the prescribed regularity bound even for structured interpolants.
On a fine mesh, quantizing coefficients can steepen local slopes, and the resulting perturbation to the H\"older seminorm is amplified by a factor that grows with the mesh resolution.
At the resolution needed for $\varepsilon$-accuracy, an $\mathcal O(\varepsilon)$ bound on coefficient errors yields only an $\mathcal O(1)$ bound on the seminorm perturbation. Direct quantization therefore does not by itself guarantee the target bound $L$.

In this paper, we construct an explicit finite-precision Transformer for matrix-valued H\"older targets on $[0,1]^{d\times n}$, with flattened dimension $D=dn$ and componentwise bound $\|f_{pq}\|_{C^{0,\lambda}}\le L$, that simultaneously controls approximation accuracy, parameter storage, and output regularity.
Our construction avoids the first obstacle by design, since its hidden parameters are exactly representable in a common fixed-point format and quantization affects only the target-dependent output coefficients. This leaves only the second obstacle, which we address directly.
Our main contributions are summarized below.
\begin{itemize}
    \item \textbf{Exact Transformer embedding and storage bounds.}
    We construct a single-attention-layer, single-head Transformer whose underlying feature network uses target-independent hidden weights in $\{0,\pm1,\pm\tfrac{1}{2}\}$, while target dependence is confined to the embedded output-coefficient matrix (Theorem~\ref{thm:main}).
    Under exact real-arithmetic forward evaluation, all scalar parameters share a common uniform fixed-point format.
    For uniform approximation error $\varepsilon$, the nonzero parameter count $M_{\mathrm{nz}}$, the common bit-width $w_\varepsilon$, and the total stored-value bit complexity satisfy
    \[
    M_{\mathrm{nz}} = \mathcal O(\varepsilon^{-D/\lambda}),\qquad
    w_\varepsilon = \mathcal O(\log(1/\varepsilon)),\qquad
    \operatorname{Bits}_{\mathrm{val}} = \mathcal O(\varepsilon^{-D/\lambda}\log(1/\varepsilon))
    \]
    (Theorem~\ref{thm:finite-precision-main}), matching the worst-case $\Omega(\varepsilon^{-D/\lambda})$ bit lower bound up to a $\log(1/\varepsilon)$ factor for fixed $(d,n,L,\lambda)$ (Remark~\ref{rem:storage-lower}).

    \item \textbf{Regularity-preserving finite-precision approximation.}
    Direct fixed-point quantization of the output coefficients achieves uniform error $\varepsilon$ but guarantees only the relaxed seminorm bound $L+\tau_\varepsilon$ with $\tau_\varepsilon=\Theta(1)$ for fixed $(D,L,\lambda)$.
    Contracting the coefficients before quantization creates a regularity margin, and roughly doubling the fractional bit-width in the schedule reduces the perturbation so that this margin absorbs it, preserving $[(\T_\varepsilon^{(\rho,\mathrm{fp})})_{pq}]_{\lambda,1}\le L$ with the same asymptotic upper-bound orders for $M_{\mathrm{nz}}$, $w_\varepsilon$, and $\operatorname{Bits}_{\mathrm{val}}$ (Corollary~\ref{cor:regularity-quantization}).

    \item \textbf{Nonparametric regression with quantized Transformers.}
    The fixed-point parameterization defines a structured finite hypothesis class $\mathcal{T}_{N,s}$ whose statistical complexity is controlled by its log-cardinality.
    With $m$ samples under sub-Gaussian noise, empirical risk minimization over $\mathcal{T}_{N,s}$ achieves expected squared prediction risk $\mathcal O((\log(em)/m)^{2\lambda/(2\lambda+D)})$, matching the classical minimax exponent of \citet{stone1982global} up to a logarithmic factor (Theorem~\ref{thm:variable-hidden}), and the same rate bound holds over a regularity-constrained subclass (Proposition~\ref{prop:constrained-erm}).
\end{itemize}

\section{Related Work}\label{sec:related-work}
\paragraph{Quantitative Transformer approximation.}
Transformer approximation theory has progressed from universality
\citep{Yun2020Are,kajitsuka2024are} to explicit rates for H\"{o}lder \citep{he2026holderbounds} and Sobolev targets \citep{jiao2026bounds} and regression guarantees \citep{lai2026standard}, generally under real-valued parameters.
For looped Transformers, \citet[Theorem~3.6]{xu2025looped} additionally bound weight magnitude and bit complexity.
Table~\ref{tab:approximation-positioning} contrasts these guarantees with ours.

\paragraph{ReLU conversion and functional regularity.}
\citet[Theorem~4.1]{hu2026relus} give a generic conversion from bounded ReLU networks to softmax-attention architectures. Their result concerns architectural simulation, whereas our analysis additionally tracks stored parameter precision and functional regularity. In another direction, \citet[Theorem~8]{furuya2026lipschitz} establish qualitative universal approximation for in-context Transformers under prescribed query- and context-Lipschitz constraints on $\mathcal P(\Omega)\times\Omega$, whereas our setting focuses on finite-dimensional Kuhn interpolants with explicit bit-width bounds. In our construction, we embed the Kuhn-triangulation ReLU interpolant of \citet{hong2024bridging} into a single-attention-layer Transformer via an exact algebraic identity which, before coefficient quantization, preserves the target H\"{o}lder bound $L$ and every valid componentwise $\ell^1$-modulus, while refining the scalar conversion of \citet[Lemma~8]{lai2026standard} to token-specific matrix outputs (Appendix~\ref{sec:conversion}).

\paragraph{Quantized and encodable approximation.}
While classical quantitative approximation theory for deep ReLU networks characterizes architectural complexity under unconstrained real parameters \citep{yarotsky2017error}, prior work on quantized and encodable networks shows that approximation guarantees depend on both the network architecture and the information stored in the weights \citep{ding2019quantized,guhring2021encodable,ou2024regimes,mao2026bitcomplexity}. This literature does not address whether a standard Transformer can retain a prescribed regularity bound under finite-precision parameterization. In the standard Transformer setting considered here, we jointly bound the number of nonzero parameters and their fixed-point precision, while additionally controlling the regularity of the resulting approximant.

\paragraph{Finite-precision computation versus stored representation.}
A separate line of work studies Transformers whose computation is restricted to finite arithmetic precision. \citet{merrill2023parallelism,merrill2023logic} characterize computational expressivity under logarithmic precision, \citet{chakrabarti2026everybit} study expressivity thresholds across precision bit-widths, and \citet{nowak2026compositional} formalize memory semantics and compositionality under causal masking. Numerical inference stability and precision thresholds have also been investigated for arithmetic reasoning \citep{feng2025precision}, mixed-precision stability \citep{budzinskiy2026stability}, and layerwise risk \citep{baek2026fragility}. In our setting, parameter values are stored at explicitly bounded precision, whereas forward evaluation is idealized as exact real arithmetic.

\begin{table}[t]
\centering
\caption{Stored-precision and prescribed-regularity guarantees in closely
related Transformer approximation results.}
\label{tab:approximation-positioning}
\footnotesize
\setlength{\tabcolsep}{2.5pt}
\renewcommand{\arraystretch}{1.10}
\begin{tabular}{@{}R{0.43\textwidth}
    >{\centering\arraybackslash}p{0.29\textwidth}
    >{\centering\arraybackslash}p{0.21\textwidth}@{}}
\toprule
Work / setting
& Stored precision
& Prescribed regularity \\
\midrule

\citet{hu2026relus}\newline
\textit{ReLU-to-attention conversion}
& --
& -- \\

\addlinespace[3pt]
\citet{xu2025looped}\newline
\textit{Looped Transformers}
& $\mathcal O(\delta^{-(n+1)d})$ bits/weight$^{a}$
& -- \\

\addlinespace[3pt]
\citet{lai2026standard}\newline
\textit{Standard Transformers; $C^{s,\lambda}$ targets}
& --
& -- \\

\addlinespace[3pt]
\citet{jiao2026bounds}\newline
\textit{Standard Transformers; H\"older/Sobolev targets}
& --
& -- \\

\addlinespace[3pt]
\citet{he2026holderbounds}\newline
\textit{Standard Transformers; H\"older targets}
& --
& -- \\

\addlinespace[3pt]
\midrule
\addlinespace[3pt]

\textbf{This paper}\newline
\textit{Standard Transformers; H\"older targets}
& $\boldsymbol{\mathcal O(\log(1/\varepsilon))}$ bits/parameter
& $\boldsymbol{\checkmark}$ \\

\bottomrule
\end{tabular}

\smallskip
\begin{minipage}{\textwidth}
\footnotesize
A dash indicates that the cited result does not establish the corresponding
guarantee. Stored precision counts bits per parameter under exact   evaluation.

\smallskip
\noindent
$^{a}$\citet[Theorem~3.6]{xu2025looped} use mesh size $\delta$ and denote
the sequence length by $N$, written as $n$ here. Their bit complexity is the
maximum number of bits required to represent a model weight.
\end{minipage}
\end{table}

\section{Preliminaries}\label{sec:preliminaries}

\paragraph{Notation.}
We write $[k]\coloneqq\{1,\dots,k\}$ for $k\in\N_+$, with $\N\coloneqq\N_+\cup\{0\}$, and $|\mathcal{S}|$ for the cardinality of a finite set $\mathcal{S}$. Bold uppercase and lowercase letters denote matrices and vectors, respectively. For $\boldsymbol{x}\in\R^d$, $\|\boldsymbol{x}\|_p$ denotes the $\ell^p$-norm ($p\in[1,\infty]$). For $\X=(x_{ij})\in\R^{d\times n}$, $\X_{:,j}$ and $\X_{i,:}$ denote its $j$-th column and $i$-th row, $\|\X\|_F$ its Frobenius norm, and $\I_n$ the $n\times n$ identity matrix. Row-major flattening $\X^{\flt}\coloneqq(x_{11},\dots,x_{1n},x_{21},\dots,x_{dn})^\top\in\R^D$ ($D\coloneqq dn$) satisfies $\|\X\|_F=\|\X^{\flt}\|_2$. For a scalar function $g$, $\|g\|_{L^\infty(\Omega)}\coloneqq\sup_{x\in\Omega}|g(x)|$ (abbreviated as $\|g\|_\infty$). We use standard asymptotic notation $\mathcal{O}(\cdot)$ and $\Theta(\cdot)$ (or $\asymp$). Appendix~\ref{app:notation} indexes all notation.

\paragraph{Target functions and regularity.}
We consider inputs from $[0, 1]^D$.
A scalar target function belongs to the H\"older space 
$C^{0,\lambda}([0,1]^D)$, $0 < \lambda \le 1$, with norm
\begin{equation}\label{eq:holder}
|f|_{C^{0,\lambda}}\coloneqq\sup_{\substack{\boldsymbol{x},\boldsymbol{y}\in[0,1]^D\\
\boldsymbol{x}\ne\boldsymbol{y}}}
\frac{|f(\boldsymbol{x})-f(\boldsymbol{y})|}
     {\|\boldsymbol{x}-\boldsymbol{y}\|_2^\lambda},
\qquad
\|f\|_{C^{0,\lambda}}\coloneqq
\max\bigl\{\|f\|_\infty,\,|f|_{C^{0,\lambda}}\bigr\}.
\end{equation}
For a matrix-valued target 
$\boldsymbol{f}:[0,1]^{d\times n}\to\R^{d\times n}$ ($D=dn$),
every scalar component $f_{pq}$ satisfies
$\|f_{pq}\|_{C^{0,\lambda}}\le L$ under row-major flattening.
We assume $L>0$, since $L=0$ is trivial.
The regularity-preserving approximant we build on 
states its guarantees in terms of an $\ell^1$-modulus of regularity.
We therefore recall this notion.

\begin{definition}[{Modulus of regularity, 
  \citet[v4, Definition~3.1, p.~9]{hong2024bridging}}]\label{def:modulus}
A function \(\omega:[0,\tau]\to[0,\infty)\) is a 
\emph{modulus of regularity} for \(f:\Omega\to\R\) with respect to 
a norm \(\|\cdot\|\) if it is nondecreasing, concave, 
\(\omega(0)=0\), and
$
|f(x)-f(y)|\le\omega(\|x-y\|)$ 
 for all $x,y\in\Omega.
$
Here \(\tau\) is any number at least the diameter of \(\Omega\).
\end{definition}
Because $\|\boldsymbol{x}-\boldsymbol{y}\|_2 
\le \|\boldsymbol{x}-\boldsymbol{y}\|_1$, 
every H\"older target with 
$\|f_{pq}\|_{C^{0,\lambda}}\le L$
also satisfies $[f_{pq}]_{\lambda,1}\le L$, where for any scalar function $g$ on $[0,1]^D$ we define the $\ell^1$-H\"older seminorm
\[
[g]_{\lambda,1} \coloneqq
\sup_{\substack{\boldsymbol{x},\boldsymbol{y}\in[0,1]^D\\
\boldsymbol{x}\ne\boldsymbol{y}}}
\frac{|g(\boldsymbol{x})-g(\boldsymbol{y})|}
     {\|\boldsymbol{x}-\boldsymbol{y}\|_1^\lambda},
\]
which corresponds to the $\ell^1$-modulus 
$\omega_H(t)=Lt^\lambda$.
This $\ell^1$-seminorm is the regularity measure controlled 
in our main results.

\paragraph{MLP and feedforward block conventions.}
Throughout, \emph{MLP} (Multilayer Perceptron) and \emph{FNN} (Feedforward Neural Network) are used synonymously
for a vector-to-vector network, distinguished from a
\emph{Feedforward (FF) block} in a Transformer that applies a
shared columnwise map to each token.
An MLP $h:\R^{d_{\mathrm{in}}}\to\R^{d_{\mathrm{out}}}$ with
$\Delta\ge2$ affine maps is $h = A_\Delta\circ\sigma_R\circ
A_{\Delta-1}\circ\cdots\circ\sigma_R\circ A_1$, where
$A_\ell(\boldsymbol{z})=\W^{(\ell)}\boldsymbol{z}
+\boldsymbol{b}^{(\ell)}$ has output dimension $w_\ell$ ($w_\Delta=d_{\mathrm{out}}$) for $\ell\in[\Delta]$, and
$\sigma_R(u)=\max\{0,u\}$ is applied elementwise.
Its affine-map depth is $\Delta$, its maximum hidden width is
$\max_{1\le\ell\le\Delta-1}w_\ell$, and its stored parameter
count is the number of nonzero entries in
$(\W^{(\ell)},\boldsymbol{b}^{(\ell)})_{\ell=1}^\Delta$.
A Feedforward block
$\F_{FF}:\R^{d_{\mathrm{in}}\times n}\to\R^{d_{\mathrm{out}}\times n}$
with $\Delta$ affine maps applies such an MLP columnwise to
$\Z\in\R^{d_{\mathrm{in}}\times n}$, with shared weights and
biases broadcast as $\boldsymbol{b}^{(\ell)}\one_{1\times n}$,
so that $[\F_{FF}(\Z)]_{:,j}=h(\Z_{:,j})$ for $j\in[n]$.

\paragraph{Kuhn interpolation and underlying MLP.}
For an integer $N\ge1$, consider the uniform grid $\{0,1/N,\ldots,1\}^D$ on $[0,1]^D$.
Throughout, we use the parity-reflected Kuhn triangulation \citep{kuhn1960combinatorial,hong2024bridging}: on each grid cell indexed by $\boldsymbol u\in\{0,\ldots,N-1\}^D$, coordinate $i$ is reflected whenever $u_i$ is odd, and the resulting cube is subdivided into $D!$ simplices along coordinate-permutation vertex chains (Appendix~\ref{app:regularity-proof}).
Enumerate the grid vertices as $\boldsymbol v_1,\ldots,\boldsymbol v_{G_N}$, where $G_N=(N+1)^D$.
For each vertex $\boldsymbol v_k$, the associated Kuhn hat function $h_{k,N}$ is continuous, affine on each simplex of the Kuhn triangulation, equals one at $\boldsymbol v_k$, and vanishes at all other grid vertices.
These hat functions are nonnegative and form a partition of unity on $[0,1]^D$.
Ordering the target components row-major as $f_r\coloneqq f_{pq}$ for $r=(p-1)n+q\in[D]$, following \citet[Theorem~4.1]{hong2024bridging} (Hong--Kratsios, hereafter HK), each component $f_r$ is approximated by its \emph{piecewise-affine Kuhn interpolant}
{\setlength{\abovedisplayskip}{4pt}
\setlength{\belowdisplayskip}{4pt}
\[
\Phi_r(\boldsymbol x)=\sum_{k=1}^{G_N}\W^{(\Delta)}_{r,k}h_{k,N}(\boldsymbol x),
\qquad \W^{(\Delta)}_{r,k}=f_r(\boldsymbol v_k),
\]}%
where the underlying hat functions $\{h_{k,N}\}$ are realized by a deep MLP.

\paragraph{Transformer architecture.}
We adopt the Transformer framework of \citet{lai2026standard} and define a Transformer $\T:\R^{d_{\mathrm{in}}\times n}\to\R^{d_{\mathrm{out}}\times n}$ of length $K$ by
$
\T = \F_{FF}^{(K)}\circ\F_{SA}^{(K)}\circ\F_{FF}^{(K-1)}\circ\cdots\circ\F_{SA}^{(1)}\circ\F_{FF}^{(0)}\circ\F_{EB},
$
initialized by an affine embedding $\F_{EB}(\X)\coloneqq\W_{EB}\X+\boldsymbol{B}_{EB}=\begin{pmatrix}\X\\\I_n\end{pmatrix}\in\R^{(d_{\mathrm{in}}+n)\times n}$ that appends the fixed one-hot positional code $\I_n$.
Set $d_0\coloneqq d_{\mathrm{in}}+n$ and $d_{K+1}\coloneqq d_{\mathrm{out}}$.
Each feedforward block $\F_{FF}^{(k)}:\R^{d_k\times n}\to\R^{d_{k+1}\times n}$ has affine-map depth $R_k$ and width $W_k$.
Each self-attention layer $\F_{SA}^{(k)}:\R^{d_k\times n}\to\R^{d_k\times n}$ with $H_k$ heads and head dimension $S_k$ is given by $\F_{SA}^{(k)}(\Z)=\Z+\sum_{h=1}^{H_k}\W_O^{(k,h)}\W_V^{(k,h)}\Z\,\sigma_S\bigl(\Z^\top(\W_K^{(k,h)})^\top\W_Q^{(k,h)}\Z\bigr)$, where $\sigma_S$ denotes column-wise softmax.
Our construction specializes to $d_{\mathrm{in}}=d_{\mathrm{out}}=d$ and length $K=1$ with a single head ($H_1=1$), structured as $\T=\F_{\mathrm{post}}\circ\F_{SA}\circ\F_{\mathrm{diag}}\circ\F_{EB}$, where $\F_{\mathrm{diag}}\coloneqq\F_{FF}^{(0)}$ diagonalizes the input, $\F_{SA}\coloneqq\F_{SA}^{(1)}$, and $\F_{\mathrm{post}}\coloneqq\F_{FF}^{(1)}$ evaluates the target network. 

The network structure is characterized by its \emph{dimension vector} $\operatorname{dim}(\T)\coloneqq(d_{\mathrm{in}},d_0,\ldots,d_K,d_{\mathrm{out}})$ and \emph{size tuple} $\operatorname{size}(\T)\coloneqq\bigl((R_0,W_0),(H_1,S_1),\ldots,(R_K,W_K)\bigr)$. The entries of $\operatorname{dim}(\T)$ specify the feature dimensions of the token representations, with $d_0$ after embedding and $d_{\mathrm{out}}$ at the output. Here $R_k$ and $W_k$ denote the affine-map depth and maximum hidden width of $\F_{FF}^{(k)}$, and $H_k$ and $S_k$ the number of heads and head size of $\F_{SA}^{(k)}$.
We denote by $B_{EB},B_{SA},B_{FF}\ge 0$ the uniform magnitude bounds on the entries of the embedding, attention, and feedforward blocks, respectively, and by $M_{EB},M_{SA},M_{FF}$ their stored nonzero parameter counts, with total stored nonzeros $M_{\mathrm{nz}}\coloneqq M_{EB}+M_{SA}+M_{FF}$.

\section{Transformer Approximation with Discrete Hidden Weights}\label{sec:thm1}

A standard obstacle in parameter quantization is that perturbing hidden weights alters intermediate representations, causing quantization errors to accumulate across layers \citep{sakr2017analytical,nagel2020adaround,frantar2023gptq} and degrading regularity by amplifying perturbations across depth \citep{lin2019defensive}. We avoid this obstacle by design, using target-independent discrete feature-extraction parameters and fixed structural scaling and gating constants. 
Target dependence enters strictly through the coefficient matrix $\W^{(\Delta)}$. Because the Kuhn interpolant is evaluated through exact algebraic identities, the network directly inherits the approximation error bound and regularity guarantees of the unquantized interpolant. Theorem~\ref{thm:main} formalizes this result before we introduce coefficient quantization in Section~\ref{sec:dyadic-approximation}.

\begin{figure}[t]
\centering
\includegraphics[width=\linewidth]{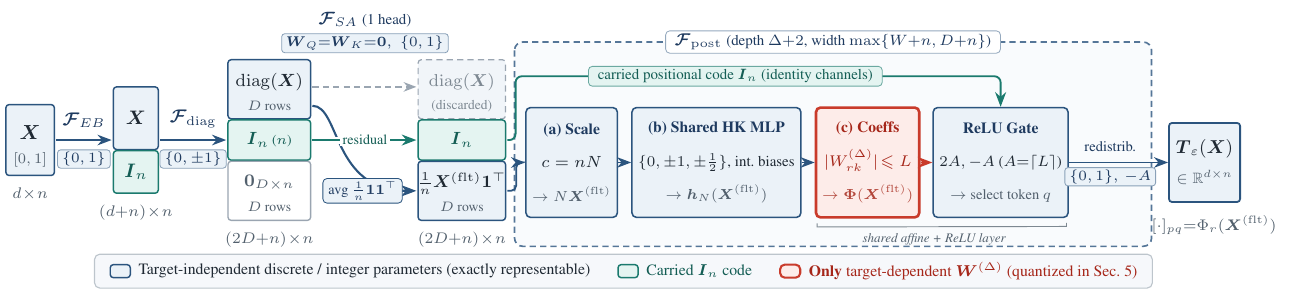}
\caption{Single-attention-layer, single-head Transformer $\T_\varepsilon = \F_{\mathrm{post}}\circ\F_{SA}\circ\F_{\mathrm{diag}}\circ\F_{EB}$ in Theorem~\ref{thm:main}. All routing, attention, scaling, HK feature, and gating parameters (slate blue) and carried positional channels $\I_n$ (teal) are target-independent and exactly representable. Target dependence enters only through $\W^{(\Delta)}$ (coral), the sole parameter family quantized in Section~\ref{sec:dyadic-approximation}, which shares one gating affine layer with the ReLU gate.}
\label{fig:architecture}
\end{figure}

\begin{theorem}[Transformer Approximation with Discrete Hidden Weights]\label{thm:main}
Let \(0<\lambda\le 1\), \(L>0\), \(D\coloneqq dn\), and let \(\boldsymbol f:[0,1]^{d\times n}\to\R^{d\times n}\) have components \(f_{pq}\in C^{0,\lambda}([0,1]^D)\) satisfying \(\|f_{pq}\|_{C^{0,\lambda}}\le L\) and sharing a common \(\ell^1\)-modulus of regularity \(\omega:[0,D]\to[0,\infty)\). For every \(\varepsilon\in(0,1)\), there exists a Transformer \(\T_\varepsilon:\R^{d\times n}\to\R^{d\times n}\) such that the following hold.
\begin{enumerate}
    \item \textbf{Architecture and exact realization.} $\T_{\varepsilon} = \F_{\mathrm{post}}\circ\F_{SA}\circ\F_{\mathrm{diag}}\circ\F_{EB}$ is a length $K=1$, single-head ($H_1=1$) Transformer computing the piecewise-affine Kuhn interpolant $[\T_{\varepsilon}(\X)]_{p,q} = \Phi_{(p-1)n+q}(\X^{\flt})$ for all $\X \in [0,1]^{d\times n}$ on the uniform grid of resolution $N=\Theta\bigl(D(L/\varepsilon)^{1/\lambda}\bigr)$ ($G_N=(N+1)^D$). Its block dimensions, affine-map depths, and widths are summarized in Table~\ref{tab:arch-summary} (with $\Delta\le\lceil\log_2D\rceil+5$ and $W\le 8DG_N$), following the conventions of Section~\ref{sec:preliminaries}.

    \item \textbf{Approximation and regularity preservation.} For every component $p\in[d]$ and $q\in[n]$,
    \begin{equation*}
    \norm{(\T_{\varepsilon})_{pq} - f_{pq}}_{L^{\infty}([0,1]^{d\times n})} \le \varepsilon,
    \qquad
    [(\T_{\varepsilon})_{pq}]_{\lambda,1} \le L,
    \end{equation*}
    and for all inputs $\X,\Y\in[0,1]^{d\times n}$, $\T_{\varepsilon}$ preserves the prescribed common $\ell^1$-modulus:
    \begin{equation*}
    |(\T_{\varepsilon})_{pq}(\X) - (\T_{\varepsilon})_{pq}(\Y)| \le \omega\bigl(\|\X^{\flt}-\Y^{\flt}\|_1\bigr).
    \end{equation*}

    \item \textbf{Discrete hidden weights and entrywise bounds.} All parameters other than the embedded HK output-coefficient matrix $\W^{(\Delta)}\in[-L,L]^{D\times G_N}$ are target-independent and take the discrete values listed in Table~\ref{tab:arch-summary} (with gating offset $A\coloneqq\lceil L\rceil$). The uniform entrywise magnitude bounds of the embedding, attention, and feedforward blocks satisfy $B_{EB}=1$, $B_{SA}=1$, and $B_{FF}=\max\{nN,\,2A\}$.

    \item \textbf{Parameter count.} The blockwise stored nonzero parameter counts satisfy $M_{EB} = d+n = \mathcal{O}(D)$, $M_{SA} = \mathcal{O}(D)$, and $M_{FF} = \mathcal{O}\bigl(D(N+1)^{D}\bigr)$. For fixed $D$, $L$, and $\lambda$, the total stored nonzeros therefore scale as $M_{\mathrm{nz}}=M_{EB}+M_{SA}+M_{FF}=\mathcal{O}(\varepsilon^{-D/\lambda})$, while both $M_{EB}$ and $M_{SA}$ remain independent of the target accuracy $\varepsilon$.
\end{enumerate}
\end{theorem}

\begin{table}[t]
\centering
\caption{Blockwise dimensions, stored parameter sets, and nonzero counts of $\T_\varepsilon$ in Theorem~\ref{thm:main} ($D=dn$, $G_N=(N+1)^D$, $A=\lceil L\rceil$, $\Delta\le\lceil\log_2 D\rceil+5$, $W\le 8DG_N$). Stage labels (a)--(c) match Figure~\ref{fig:architecture}.}
\label{tab:arch-summary}
\vspace{2pt}
\footnotesize
\setlength{\tabcolsep}{2pt}
\renewcommand{\arraystretch}{1.22}
\begin{tabular*}{\textwidth}{@{\extracolsep{\fill}} l l l r @{}}
\toprule
\textbf{Block} & \textbf{Size / Dimensions} & \textbf{Stored Weights \& Biases} & \textbf{Nonzeros} \\
\midrule
\multicolumn{4}{@{}l}{\textit{Target-independent blocks (exact in the common fixed-point format)}} \\
\addlinespace[2pt]
$\F_{EB}$ (embed) & $(d{+}n)\times n$ & $\{0,1\}$ & $d{+}n$ \\
$\F_{\mathrm{diag}}$ (FF) & depth $2$, width $2D{+}n$ & $\{0,\pm 1\}$ & $\mathcal{O}(D)$ \\
$\F_{SA}$ (attn) & $1$ head, dim $D$ & $\{0,1\}$ & $\mathcal{O}(D)$ \\
\addlinespace[2pt]
$\F_{\mathrm{post}}$ (FF) & depth $\Delta{+}2$, & \textbf{(a) Scale \& carry:} $c{=}nN$, $\I_n$ & $\mathcal{O}(DG_N)$ \\
 & width $\max\{W{+}n,D{+}n\}$ & \textbf{(b) HK (1st):} $\{0,\pm 1\}$, bias $\{0,\pm 1,\dots,\pm N\}$ & \\
 & & \textbf{(b) HK (inner):} $\{0,\pm\tfrac12\}$, bias $0$ ($+1$ penult.) & \\
 & & \textbf{Gate \& redistrib.:} $\{0,1,2A\}$, bias $-A$ & \\
\addlinespace[3pt]
\midrule
\multicolumn{4}{@{}l}{\textit{Target-dependent output coefficients (embedded in the gating layer of $\F_{\mathrm{post}}$)}} \\
\addlinespace[2pt]
\textbf{(c)} $\W^{(\Delta)}$ & $D\times G_N$ & entries in $[-L,L]$ & $\le DG_N$ \\
\bottomrule
\end{tabular*}
\end{table}

\noindent\textbf{Proof sketch.}
Choosing the grid resolution $N = \lceil(D/2)(L/\varepsilon)^{1/\lambda}\rceil = \Theta\bigl(D(L/\varepsilon)^{1/\lambda}\bigr)$ ensures that the Kuhn interpolation error is bounded by $\varepsilon$. For the parity-reflected Kuhn triangulation, \citet[Theorem~4.1]{hong2024bridging} guarantees that this interpolant preserves the prescribed modulus $\omega$. We realize this interpolant inside the Transformer in three stages (illustrated in Figure~\ref{fig:architecture}).
(i)~\emph{Embedding and diagonalization}. Append the fixed one-hot positional code $\I_n$ to $\X$ in $n$ auxiliary channels, and let $\F_{\mathrm{diag}}$ place $x_{pq}$ in row $(p-1)n+q$ of column $q$.
(ii)~\emph{Gathering and MLP evaluation}. Uniform attention $\F_{SA}$ averages the columns to $\X^{\flt}/n$. Multiplying by $nN$ yields $N\X^{\flt}$, and the feedforward layers evaluate the HK network identically across all tokens while the auxiliary channels carry the positional code.
(iii)~\emph{Gating and output routing}. Since every token receives the full $D$-dimensional MLP output, the network uses the carried positional code to route the correct components to each token. Adding an offset $A=\lceil L\rceil$ allows a ReLU gate to retain the entries assigned to token $q$ while zeroing out all others. The final affine layer subtracts $A$ and redistributes these entries, recovering the $d\times n$ matrix of interpolant values exactly: $[\T_{\varepsilon}(\X)]_{p,q} = \Phi_{(p-1)n+q}(\X^{\flt})$.
Lemma~\ref{lem:fnn-to-transformer} establishes this exact output identity, transferring both the H\"older bound and modulus preservation to $\T_\varepsilon$. Appendices~\ref{sec:conversion} and~\ref{app:precision-proofs} provide the parameter matrices and complete proofs.

\begin{remark}[Compatibility with residual feedforward layers]\label{rem:residual-ff}
The feedforward blocks in our construction do not include skip connections around intermediate ReLU layers. If an architectural formulation strictly requires residual connections across every hidden layer, the technique of \citet[Lemma~A.1]{jiao2026bounds} can embed any token-wise network into strictly residual layers. Because this transformation introduces only auxiliary weights in $\{0,\pm1\}$, it preserves our discrete parameter set without requiring higher precision, altering only the width and depth constants.
\end{remark}

\section{Finite-Precision Approximation and Regularity}\label{sec:dyadic-approximation}

With all hidden and routing weights restricted to discrete sets and the scaling and gating constants determined by $(n,N,L)$ in Theorem~\ref{thm:main}, only the target-dependent coefficient matrix $\W^{(\Delta)}$ remains to be quantized. While direct quantization controls uniform error, preserving output regularity also requires controlling how coefficient perturbations amplify the $\ell^1$-H\"older seminorm. Section~\ref{sec:regularity-quantization} analyzes this amplification and introduces pre-quantization coefficient contraction to retain the target bound $L$, and Section~\ref{sec:dyadic-quant} converts these bounds into uniform fixed-point storage guarantees (Theorem~\ref{thm:finite-precision-main} and Corollary~\ref{cor:regularity-quantization}).

\subsection{Regularity Bounds for Coefficient Perturbations}\label{sec:regularity-quantization}

For a target component $f$, let $a_k = f(\boldsymbol v_k)$ be the nodal value at grid node $\boldsymbol v_k$, and let $q_k$ be a quantized coefficient with error $e_k = q_k - a_k$.
The perturbation on the Kuhn interpolant is $\mathcal E_N \coloneqq \sum_{k=1}^{G_N} e_k h_{k,N}$.
While the partition of unity immediately bounds the uniform error by $\|\mathcal E_N\|_\infty \le \delta$ when $|e_k|\le\delta$, bounding the $\ell^1$-H\"older seminorm
requires controlling gradients across Kuhn simplices.
Lemma~\ref{lem:regularity-quantization} establishes these bounds and tracks the preserved regularity after multiplying the coefficients by $1-\rho$ before quantization.

\begin{lemma}[Uniform and H\"older Bounds under Coefficient Perturbations]\label{lem:regularity-quantization}
Fix $N\in\N_+$ and $0<\lambda\le1$. For any coefficient errors $|e_k|\le\delta$ with $\delta\ge0$,
the perturbation $\mathcal E_N\coloneqq\sum_{k=1}^{G_N}e_k h_{k,N}$ on $[0,1]^D$ satisfies
\begin{equation}\label{eq:kuhn-perturbation}
\|\mathcal E_N\|_\infty\le\delta,\qquad
[\mathcal E_N]_{\lambda,1}\le2\delta N^\lambda.
\end{equation}
Let $L>0$, $\|f\|_{C^{0,\lambda}([0,1]^D)}\le L$, and let $\Phi=\sum_{k=1}^{G_N}a_k h_{k,N}$ with $a_k=f(\boldsymbol v_k)$, and let $\eta\ge 0$ satisfy $\|\Phi-f\|_\infty\le\eta$.
If $0\le\rho<1$ and the perturbed coefficients $q_k$ satisfy
$|q_k|\le L$ and $|q_k-(1-\rho)a_k|\le\delta$, then
$\Phi^{q}\coloneqq\sum_{k=1}^{G_N} q_kh_{k,N}$ satisfies
\begin{align}
\|\Phi^{q}\|_\infty&\le L, \nonumber\\
\|\Phi^{q}-f\|_\infty&\le \underbrace{\eta}_{\text{interpolation error}} + \underbrace{\rho L}_{\text{contraction cost}} + \underbrace{\delta}_{\text{coefficient perturbation}},
\label{eq:regularity-quant-error}\\
[\Phi^{q}]_{\lambda,1}&\le \underbrace{(1-\rho)L}_{\text{contracted seminorm}} + \underbrace{2\delta N^\lambda}_{\text{seminorm perturbation}}.
\label{eq:regularity-quant-envelope}
\end{align}
\end{lemma}

\begin{figure}[t]
\centering
\includegraphics[width=\linewidth]{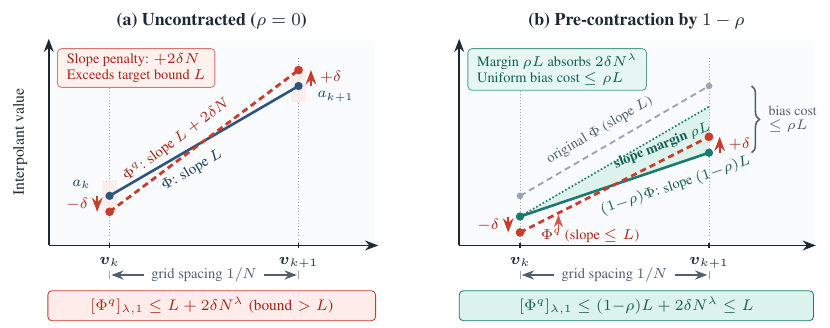}
\caption{Schematic worst-case coefficient perturbations ($|e_k|\le\delta$) along a Kuhn simplex edge of spacing $1/N$, illustrating Lemma~\ref{lem:regularity-quantization} for $\lambda=1$. \textbf{(a)}~Without contraction ($\rho=0$), opposite-sign perturbations $\pm\delta$ raise the edge slope by up to $2\delta N$, leaving only $[\Phi^q]_{\lambda,1}\le L+2\delta N^\lambda$. \textbf{(b)}~Pre-contracting by $1-\rho$ creates a slope margin $\rho L$ that absorbs $2\delta N^\lambda$ whenever $2\delta N^\lambda\le\rho L$, preserving $[\Phi^q]_{\lambda,1}\le L$ at uniform bias cost at most $\rho L$.}
\label{fig:contraction}
\end{figure}

Figure~\ref{fig:contraction} illustrates the geometric intuition behind Lemma~\ref{lem:regularity-quantization}: direct quantization can steepen local slopes. Consecutive vertices of a Kuhn simplex are only $1/N$ apart in one coordinate, so perturbing coefficients by at most $\delta$ can shift an edge difference by up to $2\delta$ and steepen the edge slope by up to $2\delta N$. Combining this slope bound with $\|\mathcal E_N\|_\infty\le\delta$ yields the $2\delta N^{\lambda}$ seminorm penalty in~\eqref{eq:kuhn-perturbation}, leaving the uncontracted case ($\rho=0$) with only the relaxed bound $[\Phi^{q}]_{\lambda,1}\le L+2\delta N^{\lambda}$.

Pre-contraction resolves this issue. Scaling the coefficients by $1-\rho$ lowers the base seminorm bound to $(1-\rho)L$, leaving a margin $\rho L$ that absorbs the penalty whenever $2\delta N^{\lambda}\le\rho L$. The cost is a uniform bias of at most $\rho L$ in~\eqref{eq:regularity-quant-error}. Corollary~\ref{cor:regularity-quantization} keeps this bias at $\rho L=\eta\le\varepsilon/3$ and chooses enough fractional bits in Section~\ref{sec:dyadic-quant} so that $2\delta N^{\lambda}\le\eta$.

\subsection{Uniform Fixed-Point Quantization and Storage Bounds}\label{sec:dyadic-quant}
Building on the perturbation bounds of Section~\ref{sec:regularity-quantization}, we quantize the output coefficients on a uniform fixed-point grid and derive bit-width bounds for stored parameters. Given a dynamic range bound $R>0$ and a fractional-bit budget $s\in\N_+$, define
\begin{equation}\label{eq:dyadic-codebook}
\mathcal D_s(R) \coloneqq 2^{-s}\mathbb Z\cap[-R,R] = \bigl\{2^{-s}k : k\in\mathbb Z,\;|k|\le\lfloor 2^s R\rfloor\bigr\},
\end{equation}
which contains at most $2^{s+1}(R+1)$ rational points. For any scalar value $z\in[-R,R]$, truncation toward zero is defined by
\begin{equation}\label{eq:dyadic-quantizer}
\mathsf Q_s(z) \coloneqq 2^{-s}\operatorname{sgn}(z)\bigl\lfloor 2^s|z|\bigr\rfloor,
\qquad \operatorname{sgn}(0)=0.
\end{equation}
By definition, the quantized value satisfies $\mathsf Q_s(z)\in\mathcal D_s(R)$, $|\mathsf Q_s(z)|\le |z|$, and $|\mathsf Q_s(z)-z|<2^{-s}$. This guarantees that the truncation error on every quantized coefficient is bounded by $2^{-s}$, directly matching the perturbation tolerance $\delta$ analyzed in Lemma~\ref{lem:regularity-quantization}.

\paragraph{Common fixed-point format.}
Let $\Theta_{\mathrm{val}}(\T)$ denote the collection of all scalar parameters in $\T$. When these parameters take values in $\mathcal D_{s_{\mathrm{fp}}}(B)$ for a dynamic range bound $B \ge 1$, each entry requires at most $w = 1 + s_{\mathrm{fp}} + \lceil\log_2(B+1)\rceil$ bits, covering one sign bit, $s_{\mathrm{fp}}$ fractional bits, and the necessary dynamic range. Storing the $M_{\mathrm{nz}}(\T)$ nonzero parameters thus requires $\operatorname{Bits}_{\mathrm{val}}(\T) = M_{\mathrm{nz}}(\T)w$ bits, representing the storage footprint of the parameter values without structural indexing overhead. Applying this quantization scheme to Theorem~\ref{thm:main} yields our main finite-precision approximation guarantee.

\begin{theorem}[Finite-Precision Transformer Approximation with Controlled Regularity Bounds]\label{thm:finite-precision-main}
Let $D=dn$, $L>0$, and $0<\lambda\le1$. Let $\boldsymbol{f} : [0,1]^{d\times n}\to\R^{d\times n}$ have components $f_{pq}$
satisfying $\|f_{pq}\|_{C^{0,\lambda}}\le L$ under row-major flattening. For $0<\varepsilon<1$, set
\begin{equation}\label{eq:direct-fp-schedule}
\eta=\frac{\varepsilon}{2},\qquad N=\left\lceil\frac D2\left(\frac{2L}{\varepsilon}\right)^{1/\lambda}\right\rceil,\qquad s_{\mathrm{fp}}=\left\lceil\log_2\frac{2}{\varepsilon}\right\rceil.
\end{equation}
Quantizing the output coefficients in Theorem~\ref{thm:main} as $Q^{\mathrm{fp}}_{rk}=\mathsf Q_{s_{\mathrm{fp}}}(f_r(\boldsymbol v_k))$ yields a finite-precision Transformer $\T_\varepsilon^{\mathrm{fp}}$ satisfying the following properties.
\begin{enumerate}
    \item \textbf{Approximation and regularity.} For every $p\in[d]$ and $q\in[n]$, $\|(\T_\varepsilon^{\mathrm{fp}})_{pq}-f_{pq}\|_{L^\infty}\le\varepsilon$, $\|(\T_\varepsilon^{\mathrm{fp}})_{pq}\|_{L^\infty}\le L$, and $[(\T_\varepsilon^{\mathrm{fp}})_{pq}]_{\lambda,1}\le L+\tau_\varepsilon$ with $\tau_\varepsilon\coloneqq2^{1-s_{\mathrm{fp}}}N^\lambda$.
    \item \textbf{Common fixed-point representation.} All scalar parameters satisfy $\Theta_{\mathrm{val}}(\T_\varepsilon^{\mathrm{fp}}) \subseteq 2^{-s_{\mathrm{fp}}}\mathbb Z\cap[-B_\varepsilon,B_\varepsilon]$ and admit representations of a common bit-width $w_\varepsilon=1+s_{\mathrm{fp}}+\lceil\log_2(B_\varepsilon+1)\rceil$, where $B_\varepsilon=\max\{nN,2\lceil L\rceil\}$.
    \item \textbf{Complexity orders.}
    \[
    M_{\mathrm{nz}}(\T_\varepsilon^{\mathrm{fp}})=\mathcal O(\varepsilon^{-D/\lambda}),\qquad
    w_\varepsilon=\mathcal O(\log(1/\varepsilon)),\qquad
    \operatorname{Bits}_{\mathrm{val}}(\T_\varepsilon^{\mathrm{fp}})=\mathcal O(\varepsilon^{-D/\lambda}\log(1/\varepsilon)).
    \]
\end{enumerate}
\end{theorem}

\begin{remark}[Uniform format versus layer-wise codebook encoding]\label{rem:bit-share}
Theorem~\ref{thm:finite-precision-main} places all parameters in one global fixed-point format for uniform accounting. The construction also admits an optional layer-wise codebook encoding (Proposition~\ref{prop:bit-share}): the target-independent hidden feature and attention weights require at most two code bits per entry in layer-specific codebooks, while $c=nN$ and $A=\lceil L\rceil$ can be value-shared. Only the first-layer grid biases and output coefficients require higher resolution, a split related in spirit to mixed-precision quantization.
\end{remark}

While Theorem~\ref{thm:finite-precision-main} controls uniform error with a fractional-bit count $s_{\mathrm{fp}} \asymp \log_2(1/\varepsilon)$, direct truncation leaves a seminorm-perturbation bound $\tau_\varepsilon = 2^{1-s_{\mathrm{fp}}}N^\lambda = \Theta(1)$ (Appendix~\ref{app:finite-precision}), so the target bound $L$ is no longer guaranteed. Retaining the exact bound $L$ rather than the relaxed bound $L+\tau_\varepsilon$ requires absorbing this perturbation. By combining the coefficient contraction of Lemma~\ref{lem:regularity-quantization} with roughly twice the fractional bits, Corollary~\ref{cor:regularity-quantization} restores the bound $L$ without changing the asymptotic parameter count or storage orders.

\begin{corollary}[Quantized Approximation Preserving the Target H\"older Bound]\label{cor:regularity-quantization}
Under the H\"older assumptions of Theorem~\ref{thm:main}, fix $0<\varepsilon<1$ and set
\begin{equation*}
\eta=\frac{\min\{\varepsilon,L\}}{3},\qquad \rho=\frac{\eta}{L},\qquad N=\left\lceil\frac D2\left(\frac L\eta\right)^{1/\lambda}\right\rceil,\qquad s_{\mathrm{fp}}=\left\lceil\log_2\!\left(\frac{2N^\lambda}{\eta}\right)\right\rceil.
\end{equation*}
Quantizing the contracted coefficients as $Q^{(\rho,\mathrm{fp})}_{rk}=\mathsf Q_{s_{\mathrm{fp}}}((1-\rho)f_r(\boldsymbol v_k))$ produces a finite-precision Transformer $\T_\varepsilon^{(\rho,\mathrm{fp})}$ whose components satisfy
\begin{equation*}
\|(\T_\varepsilon^{(\rho,\mathrm{fp})})_{pq}-f_{pq}\|_{L^\infty}\le\varepsilon,
\qquad
[(\T_\varepsilon^{(\rho,\mathrm{fp})})_{pq}]_{\lambda,1}\le L,
\qquad
\|(\T_\varepsilon^{(\rho,\mathrm{fp})})_{pq}\|_{L^\infty}\le(1-\rho)L
\end{equation*}
for all $p\in[d]$ and $q\in[n]$. This parameter schedule uses $s_{\mathrm{fp}}=2\log_2(1/\varepsilon)+\mathcal O(1)$ fractional bits and preserves the same proved upper-bound orders:
\[
M_{\mathrm{nz}}(\T_\varepsilon^{(\rho,\mathrm{fp})})=\mathcal O(\varepsilon^{-D/\lambda}),\qquad
w_\varepsilon=\mathcal O(\log(1/\varepsilon)),\qquad
\operatorname{Bits}_{\mathrm{val}}(\T_\varepsilon^{(\rho,\mathrm{fp})})=\mathcal O(\varepsilon^{-D/\lambda}\log(1/\varepsilon)).
\]
\end{corollary}

\begin{remark}[Storage lower bound]\label{rem:storage-lower}
For fixed $D$, $L$, and $\lambda$, metric-entropy bounds for the H\"older ball $\mathcal B_L\coloneqq\{f:[0,1]^D\to\R:\|f\|_{C^{0,\lambda}}\le L\}$ \citep{kolmogorov1959entropy} imply that any fixed rule mapping bit strings to approximating functions (a fixed decoder in the sense of \citet{ou2024regimes}, such as a fixed-architecture quantized network) requires $\Omega(\varepsilon^{-D/\lambda})$ bits in the worst case to approximate every $f\in\mathcal B_L$ within $L^\infty$ error $\varepsilon$ \citep{ou2024regimes,mao2026bitcomplexity}; the same bound extends to matrix-valued targets (Appendix~\ref{app:finite-precision}). In our construction, for fixed $(d,n,L,\lambda)$ and prescribed $\varepsilon$, the architecture and active parameter slots are target-independent. Encoding these $\mathcal O(\varepsilon^{-D/\lambda})$ parameters in a fixed order (including zero output coefficients, so no positional indices are stored) uses $\mathcal O(\varepsilon^{-D/\lambda}\log(1/\varepsilon))$ bits in total. Both Theorem~\ref{thm:finite-precision-main} and Corollary~\ref{cor:regularity-quantization} therefore match the worst-case lower bound up to a $\log(1/\varepsilon)$ factor, with Corollary~\ref{cor:regularity-quantization} additionally preserving the bound $L$.
\end{remark}

Structural assumptions can still improve constructive bounds. For example, \citet[Section~4.4]{Yun2020Are} obtain an $n!$-fold reduction in parameter count from permutation equivariance relative to a flattened residual-network construction under $L^p$ approximation ($1\le p<\infty$). Reducing the worst-case storage exponent in $1/\varepsilon$, however, requires a target class with a lower metric-entropy exponent \citep{mao2026bitcomplexity}.

\section{Nonparametric Regression with Finite-Precision Transformers}\label{sec:generalization}
We now study the statistical performance of the finite-precision Transformer class constructed above.

\paragraph{Regression model.}
Let $(\X_i, \Y_i)_{i=1}^m$ be i.i.d.~pairs in $[0,1]^{d\times n} \times \R^{d\times n}$ generated by
\begin{equation}\label{eq:regression-model}
\Y_i = \boldsymbol{f}_0(\X_i) + \boldsymbol{\xi}_i, \qquad i = 1, \dots, m.
\end{equation}
Fix $L>0$ and $\lambda \in (0,1]$, and assume that each component of the unknown regression function $\boldsymbol{f}_0: [0,1]^{d\times n} \to \R^{d\times n}$ satisfies $\|(f_0)_{pq}\|_{C^{0,\lambda}} \le L$. The noise matrices $\boldsymbol{\xi}_i \in \R^{d\times n}$ are conditionally mean-zero and sub-Gaussian with parameter $\sigma^2$ under the Frobenius inner product:
\begin{equation}\label{eq:noise-cond}
\mathbb{E}[\boldsymbol{\xi}_i \mid \X_i] = \zero_{d\times n},
\qquad
\mathbb{E}\!\left[\exp\bigl(\langle\boldsymbol{u}, \boldsymbol{\xi}_i\rangle_F\bigr) \mid \X_i\right]
\le \exp\!\left(\frac{\sigma^2}{2}\norm{\boldsymbol{u}}_F^2\right)
\quad\text{a.s.},\;\; \forall\boldsymbol{u}\in\R^{d\times n}.
\end{equation}
We evaluate predictors using the squared Frobenius loss $\ell(\T; \X, \Y) \coloneqq \|\T(\X) - \Y\|_F^2$. The prediction performance is measured by the population risk $\|\T - \boldsymbol{f}_0\|_{L^2(P_{\X})}^2 \coloneqq \mathbb{E}_{\X}\norm{\T(\X) - \boldsymbol{f}_0(\X)}_F^2$ evaluated on an independent test covariate $\X \sim P_{\X}$, with empirical risk $\frac{1}{m}\sum_{i=1}^m \|\T(\X_i) - \Y_i\|_F^2$ on the training sample.

\paragraph{Structured finite-precision hypothesis class.}
For grid resolution $N\in\N_+$ and fractional precision $s\in\N_+$, we define a finite hypothesis class $\mathcal{T}_{N,s}$ of quantized Transformers by separating the parameters of Section~\ref{sec:thm1} into fixed structural components and variable discrete entries:
\begin{itemize}
    \item \emph{Fixed structural blocks.} The prefix $\F_{SA}\circ\F_{\mathrm{diag}}\circ\F_{EB}$ and the scaling and gating constants ($nN$, $2A$, $-A$ with $A=\lceil L\rceil$) inside $\F_{\mathrm{post}}$ are fixed to their constructive values (allowing the prefix to vary over its discrete sets adds only $\mathcal{O}(D)$ to $\log|\mathcal{T}_{N,s}|$).
    \item \emph{Variable discrete parameters.} Within $\F_{\mathrm{post}}$, an internal configuration $\vartheta\in\mathcal{P}_{N,s}$ specifies (i)~the active hidden weights on the support $\mathcal{M}_N$ ($|\mathcal{M}_N|\le M_{FF}=\mathcal{O}(DG_N)$), taking values in $\{0,\pm1\}$ in the first hidden layer and $\{0,\pm1/2\}$ in internal hidden layers, and (ii)~the first-layer grid biases in $\{-N,\dots,N\}$, while the output matrix $Q$ varies in $\mathcal{D}_s(L)^{D\times G_N}$ with $\mathcal{D}_s(L)=2^{-s}\mathbb{Z}\cap[-L,L]$. The finite set $\mathcal{P}_{N,s}$ contains the constructive choice $\vartheta_N^\star$.
\end{itemize}
Let $\T_{\vartheta,Q}$ denote the resulting Transformer, and append the elementwise clipping operator $\Pi_A(z)\coloneqq\min\{A,\max\{-A,z\}\}$ to keep predictions in $[-A,A]^{d\times n}$. The resulting finite-precision hypothesis class is
\begin{equation}\label{eq:hyp-class}
\mathcal{T}_{N,s} \coloneqq \bigl\{\Pi_A \circ \T_{\vartheta,Q} : \vartheta \in \mathcal{P}_{N,s},\; Q \in \mathcal{D}_s(L)^{D\times G_N}\bigr\}.
\end{equation}

\begin{theorem}[Nonparametric Regression with Quantized Transformers]\label{thm:variable-hidden}
In the regression setting above, let the sample size be $m\ge2$. For the class $\mathcal{T}_{N_m,s_m}$ in~\eqref{eq:hyp-class}, choose grid resolution $N_m \coloneqq \lceil\frac{D}{2}(\frac{m}{\log(em)})^{\frac{1}{2\lambda+D}}\rceil$ and fractional-bit count $s_m \coloneqq \lceil\frac{\lambda}{2\lambda+D}\log_2m\rceil$. Then any measurable empirical risk minimizer $\hat\T_m \in \mathcal{T}_{N_m,s_m}$ for the squared Frobenius loss satisfies
\begin{equation}\label{eq:erm-risk-bound}
\mathbb{E}\norm{\hat\T_m - \boldsymbol{f}_0}_{L^2(P_{\X})}^2
= \mathcal{O}\!\left(\left(\frac{\log(em)}{m}\right)^{\frac{2\lambda}{2\lambda+D}}\right).
\end{equation}
\end{theorem}

The unconstrained ERM in Theorem~\ref{thm:variable-hidden} need not preserve the H\"older bound $L$ of Corollary~\ref{cor:regularity-quantization}. Imposing this bound retains the risk upper-bound order.

\begin{proposition}[Regularity-Constrained Empirical Risk Minimization]\label{prop:constrained-erm}
In the setting of Theorem~\ref{thm:variable-hidden}, retain $N_m$ and set
\begin{equation*}
c_{D,L,\lambda}\coloneqq\max\!\left\{0,\log_2\!\left(\frac{2^{1-\lambda}(D+2)^{2\lambda}}{LD^\lambda}\right)\right\},
\qquad
s_m'\coloneqq\Bigl\lceil\frac{2\lambda}{2\lambda+D}\log_2 m+c_{D,L,\lambda}\Bigr\rceil.
\end{equation*}
Define
\begin{equation*}
\mathcal H_m\coloneqq\bigl\{\T\in\mathcal T_{N_m,s_m'}:\ [(\T)_{pq}]_{\lambda,1}\le L\ \text{and}\ \|(\T)_{pq}\|_{L^\infty}\le L\ \text{for all } p\in[d],\,q\in[n]\bigr\}.
\end{equation*}
Then $\mathcal H_m$ is nonempty and $s_m'=\mathcal O(\log m)$ for fixed $(D,L,\lambda)$. Any measurable empirical risk minimizer $\tilde\T_m\in\mathcal H_m$ for the squared Frobenius loss satisfies~\eqref{eq:erm-risk-bound} with $\hat\T_m$ replaced by $\tilde\T_m$.
\end{proposition}

\begin{remark}[Convergence rate, complexity balance, and metric scope]\label{rem:regularity-scope}
Whereas continuous analyses bound capacity via metric entropy or VC-dimension over real parameter sets \citep{he2026holderbounds,jiao2026bounds,lai2026standard}, our fixed-point parameterization yields finite classes with $\log|\mathcal H_m|\le\log|\mathcal T_{N_m,s_m'}|=\mathcal O(DG_{N_m}\log m)$ for fixed $(D,L,\lambda)$.
For the constructive comparison element in Theorem~\ref{thm:variable-hidden}, the fractional precision $s_m$ keeps the truncation error negligible relative to the spatial interpolation error at resolution $N_m$, while balancing the approximation error against the discrete capacity term $m^{-1}\log|\mathcal T_{N_m,s_m}|$ produces the logarithmic factor in~\eqref{eq:erm-risk-bound}.
The resulting risk upper bound matches the classical $\lambda$-H\"older minimax exponent \citep{stone1982global} up to a logarithmic factor, as in the real-valued analysis of \citet{lai2026standard}.
In Proposition~\ref{prop:constrained-erm}, coefficient contraction at precision $s_m'=\mathcal O(\log m)$ yields a comparison element in $\mathcal H_m$ with error $\mathcal O(N_m^{-\lambda})$, retaining the same approximation and complexity orders (Appendix~\ref{app:constrained-erm}).

The bound $L$ is preserved in the $\ell^1$ metric. The Euclidean target assumption implies the $\ell^1$ bound required by the HK interpolant. Conversely, since $\|\boldsymbol x\|_1\le\sqrt D\,\|\boldsymbol x\|_2$, any $\T\in\mathcal H_m$ satisfying $[(\T)_{pq}]_{\lambda,1}\le L$ also satisfies the Euclidean H\"older bound $|(\T)_{pq}|_{C^{0,\lambda}}\le D^{\lambda/2}L$. The H\"older exponent $\lambda$ is unchanged, while the guaranteed Euclidean constant grows by $D^{\lambda/2}$.
\end{remark}

\section{Conclusion}\label{sec:discussion}

This paper establishes explicit approximation and regularity-preservation guarantees for finite-precision Transformers approximating matrix-valued $C^{0,\lambda}$ targets. By embedding Kuhn interpolants into a single-attention-layer architecture with discrete hidden weights, our construction achieves uniform error $\varepsilon$ using $\mathcal{O}(\varepsilon^{-D/\lambda})$ nonzero parameters and a common $\mathcal{O}(\log(1/\varepsilon))$-bit fixed-point format, while preserving the prescribed $\ell^1$-H\"older bound $L$. Pre-quantization coefficient contraction absorbs the $N^\lambda$-amplification of perturbations without increasing asymptotic parameter or bit complexity. For nonparametric regression, empirical risk minimization over this structured finite-precision class matches the classical H\"older minimax exponent up to a logarithmic factor, including when constrained to satisfy the bound $L$.

While our analysis focuses on stored parameter precision under exact evaluation and uniform attention, natural directions for future work include (i) extending guarantees to full-network activation quantization, (ii) obtaining comparable approximation, bit-width, and regularity guarantees with content-adaptive attention, and (iii) developing computationally tractable estimators for the structured finite-precision class with risk bounds comparable to those of exact empirical risk minimization.

\bibliographystyle{plainnat}
\bibliography{ref}
\clearpage
\appendix
\section{Notation Reference and Architectural Conventions}\label{app:notation}

Tables~\ref{tab:notation-1a}, \ref{tab:notation-1b}, and
\ref{tab:notation-3} collect the main notation used throughout the paper.
Each entry includes the symbol, its type or dimensions, a brief description,
and the section or equation where it is first defined. 

\begingroup
\small
\begin{longtable}{@{} R{0.20\linewidth} R{0.29\linewidth} R{0.44\linewidth} @{}}
\caption{Notation reference, Part I: dimensions, matrix operations, and function spaces.}\label{tab:notation-1a}\\
\toprule
\textbf{Symbol} & \textbf{Type / Dimension} & \textbf{Description \& First Definition} \\
\midrule
\endfirsthead
\toprule
\textbf{Symbol} & \textbf{Type / Dimension} & \textbf{Description \& First Definition} \\
\midrule
\endhead
\multicolumn{3}{@{}l}{\textbf{Matrix spaces and representations}}\\
\addlinespace
$d, n; D$ & $\N_+$ & Token dimension, sequence length, and flattened dimension $D=dn$ (\S\ref{sec:preliminaries}) \\
$\X$ & $\R^{d\times n}$ & Input token matrix in $[0,1]^{d\times n}$ (\S\ref{sec:preliminaries}) \\
$\X^{\flt}$ & $\R^{dn}$ & Row-major flattening\\
$\widetilde{\X}$ & $\R^{(d+n)\times n}$ & Augmented input, \eqref{eq:augmented} \\
$\Z$ & $\R^{(2dn+n)\times n}$ & Intermediate output of $\F_{FF,1}$ \\
$\norm{\boldsymbol{g}}_{L^\infty,\ell^\infty(\Omega)}$ & scalar & Supremum of the entrywise maximum norm on $\Omega$ (\S\ref{subsec:Realization of the Kuhn-Triangulation MLP}) \\
$\mathbf{u}_i$ & $\R^D$ & $i$-th standard unit basis vector in $\R^D$, \eqref{eq:kuhn-simplex-spine} \\
$\I_n$ & $\R^{n\times n}$ & Fixed one-hot positional code block appended to the input~\eqref{eq:augmented} \\
$\diag(\X)$ & $\R^{dn\times n}$ & Vertical stack of the diagonal blocks $\diag(\X_{i,:})$, $i\in[d]$ (Lemma~\ref{lem:ff1}) \\
\addlinespace
\multicolumn{3}{@{}l}{\textbf{Function spaces and regularity}}\\
\addlinespace
$C^{0,\lambda}(\Omega)$ & Banach space & H\"older space, \eqref{eq:holder} \\
$[g]_{\lambda,1}$ & seminorm & H\"older seminorm on $[0,1]^D$ using the $\ell^1$ metric (\S\ref{sec:preliminaries}) \\ 
$\omega$ & $[0,\tau]\to[0,\infty)$ & Modulus of regularity for $\tau\ge\operatorname{diam}_{\ell^1}(\Omega)$ (Def.~\ref{def:modulus}) \\
\addlinespace
\multicolumn{3}{@{}l}{\textbf{Sets and asymptotic notation}}\\
\addlinespace
$|\mathcal{S}|$ & $\N$ & Cardinality of a finite set $\mathcal{S}$ (\S\ref{sec:preliminaries}) \\
$\mathcal{O}(\cdot)$ & asymptotic bound & Asymptotic upper bound: $|a_n|\le C|b_n|$ for constant $C>0$ (\S\ref{sec:preliminaries}) \\
$\Theta(\cdot)$, $\asymp$ & asymptotic order & Same-order scaling: $c_1|b_n|\le |a_n|\le c_2|b_n|$ for constants $c_1,c_2>0$ (\S\ref{sec:preliminaries}) \\
\bottomrule

\end{longtable}
\endgroup

\begingroup
\small
\begin{longtable}{@{} R{0.20\linewidth} R{0.29\linewidth} R{0.44\linewidth} @{}}
\caption{Notation reference, Part II: Transformer architecture and the Kuhn-triangulation MLP.}\label{tab:notation-1b}\\
\toprule
\textbf{Symbol} & \textbf{Type / Dimension} & \textbf{Description \& First Definition} \\
\midrule
\endfirsthead
\toprule
\textbf{Symbol} & \textbf{Type / Dimension} & \textbf{Description \& First Definition} \\
\midrule
\endhead
\multicolumn{3}{@{}l}{\textbf{Transformer architecture}}\\
\addlinespace
$\F_{FF}$ & $\R^{d_{\mathrm{in}}\times n}\to\R^{d_{\mathrm{out}}\times n}$ & Feedforward block (column-wise) \\
$\F_{SA}^{(k)}$ & $\R^{d_k\times n}\to\R^{d_k\times n}$ & Self-attention layer with skip connection \\
$\F_{EB}$ & $\R^{d_{\mathrm{in}}\times n}\to\R^{d_0\times n}$ & Affine embedding layer \\
$\T$ & $\R^{d_{\mathrm{in}}\times n}\to\R^{d_{\mathrm{out}}\times n}$ & Full Transformer \\
$K$ & $\N_+$ & Transformer length; number of self-attention stages \\
$d_{\mathrm{in}},d_k,d_{\mathrm{out}}$ & $\N_+$ & Channel dimensions in $\operatorname{dim}(\T)=(d_{\mathrm{in}},d_0,\ldots,d_K,d_{\mathrm{out}})$, $k=0,\ldots,K$ \\
$R_k$, $W_k$ & $\N_+$ & Affine-map depth and maximum hidden width of $\F_{FF}^{(k)}$, $k=0,\ldots,K$ \\
$H_k$, $S_k$ & $\N_+$ & Number of heads and head size of $\F_{SA}^{(k)}$, $k=1,\ldots,K$ \\
$B_{EB},B_{FF},B_{SA}$ & $[0,\infty)$ & Weight bounds (embedding, FF, SA) \\
$M_{EB},M_{FF},M_{SA}$; $M_{\mathrm{nz}}$ & $\N$ & Blockwise and total stored-nonzero counts (\S\ref{sec:preliminaries}, \S\ref{sec:thm1}, \S\ref{sec:dyadic-quant}) \\
$\Theta_{\mathrm{val}}(\T)$ & set & Set of stored scalar parameter values in $\T$ (\S\ref{sec:dyadic-quant}) \\
$\operatorname{Bits}_{\mathrm{val}}(\T)$ & $\N$ & Total bit count of stored scalar parameter values (\S\ref{sec:dyadic-quant}) \\
$w$ & $\N_+$ & Uniform fixed-point bit-width per scalar (\S\ref{sec:dyadic-quant}) \\
$s_{\mathrm{fp}}$ & $\N_+$ & Fractional-bit count for dyadic quantization (\S\ref{sec:dyadic-quant}, Theorem~\ref{thm:finite-precision-main}) \\
$A$ & $\N_+$ & Gating constant $\lceil L\rceil$, \eqref{eq:gated-output} \\
$\sigma_R$ & $\R\to\R_{\ge 0}$ & ReLU activation \\
$\sigma_S$ & $\R^{n\times n}\to(0,1]^{n\times n}$ & Column-wise softmax, $(\sigma_S(\boldsymbol{A}))_{ij} = \frac{e^{A_{ij}}}{\sum_{k=1}^n e^{A_{kj}}}$ \\
\addlinespace
\multicolumn{3}{@{}l}{\textbf{Kuhn-triangulation MLP (Theorem~\ref{thm:hk}, Prop.~\ref{prop:hk-params})}}\\
\addlinespace
$\Phi$, $\widetilde\Phi$; $\boldsymbol{\Phi}$, $\widetilde{\boldsymbol{\Phi}}$ & $\R^D\to\R$; $\R^D\to\R^D$ & Global ReLU realizations of the scalar and vector-valued final-/integer-grid HK approximants. Their Kuhn-hat identities are used on $[0,1]^D$ and $[0,N]^D$, respectively \\
$\Phi_r$, $\widetilde\Phi_r$ & $\R^D\to\R$ & Scalar components of $\boldsymbol{\Phi}$, $\widetilde{\boldsymbol{\Phi}}$ (vector-valued stacking convention in \S\ref{sec:external}) \\
$\Delta$ & $\N_+$, $\Delta-1\le\lceil\log_2 D\rceil+4$ & Affine-map count; Hong--Kratsios depth is $\Delta-1$ \\
$W$ & $\N_+$, $\le 8D(N+1)^D$ & Width of the Kuhn-triangulation MLP \\
$w_\ell$ ($1\le\ell\le\Delta-1$) & $\N_+$, $w_\ell\le W$ & Width of hidden layer $\ell$ (\S\ref{sec:preliminaries}) \\
$N$ & $\N_+$ & Grid parameter, $N=\Theta(D(L/\varepsilon)^{1/\lambda})$ \\
$G_N$ & $\N_+$, $(N+1)^D$ & Number of Kuhn-hat functions at grid resolution $N$ (vector-valued stacking convention in \S\ref{sec:external}) \\
$\boldsymbol{v}_k$ & $[0,1]^D$ & Grid vertices $\boldsymbol{v}_k\in\{0,1/N,\dots,1\}^D$, $k=1,\dots,G_N$ (\S\ref{sec:preliminaries}) \\
$\W^{(1)}$ & $\R^{w_1\times D}$, $w_1\le W$ & Stored first-layer weights, entries in $\{0,\pm1\}$  \\
$\W^{(\ell)}$ ($2\le \ell\le\Delta-1$) & $\R^{w_\ell\times w_{\ell-1}}$, $w_\ell\le W$ & HK internal hidden weights, entries in $\{0,\pm1/2\}$ \\
$\W^{(\Delta)}$ & $\R^{D\times(N+1)^D}$ & Coefficient matrix over Kuhn hat functions, $\max_{r,k}|\W^{(\Delta)}_{r,k}|\le L$ \\
$\boldsymbol{b}^{(1)}$ & $\R^{w_1}$ & First-layer biases, entries in $\{0,\pm1,\dots,\pm N\}$ \\
$\boldsymbol{b}^{(\ell)}$ ($2\le \ell\le\Delta-1$) & $\R^{w_\ell}$, $w_\ell\le W$ & Comparison biases zero; HK penultimate hidden biases $+1$ (Prop.~\ref{prop:hk-params}) \\
$\boldsymbol{b}^{(\Delta)}$ & $\R^D$ & MLP output bias ($=\zero$) \\
$\hat{h}_k$ & $[0,N]^{D}\to[0,1]$ & Integer-grid Kuhn hat function \\
$\hat{\boldsymbol h}$ & $[0,N]^D\to[0,1]^{G_N}$ & Vector of integer-grid Kuhn hat functions (vector-valued stacking convention in \S\ref{sec:external}) \\
$h_{k,N}$; $\boldsymbol h_N$ & $[0,1]^D\to[0,1]$; $[0,1]^D\to[0,1]^{G_N}$ & Kuhn hat function and stacked hat vector on the final domain \([0,1]^D\), $h_{k,N}(\boldsymbol x)=\hat h_k(N\boldsymbol x)$ \\
\bottomrule

\end{longtable}
\endgroup

\begingroup
\small
\begin{longtable}{@{} R{0.20\linewidth} R{0.29\linewidth} R{0.44\linewidth} @{}}
\caption{Notation reference, Part III: FNN-to-Transformer conversion, self-attention, and generalization.}\label{tab:notation-3}\\
\toprule
\textbf{Symbol} & \textbf{Type / Dimension} & \textbf{Description \& First Definition} \\
\midrule
\endfirsthead
\toprule
\textbf{Symbol} & \textbf{Type / Dimension} & \textbf{Description \& First Definition} \\
\midrule
\endhead
\multicolumn{3}{@{}l}{\textbf{FNN-to-Transformer conversion (\S\ref{sec:conversion})}}\\
\addlinespace
$\F_{\mathrm{diag}}=\F_{FF,1}=\F_{FF}^{(0)}$ & $\R^{(d+n)\times n}\to\R^{(2dn+n)\times n}$ & Diagonalization block (Lemma~\ref{lem:ff1}) \\
$\F_{SA}=\F_{SA}^{(1)}$ & $\R^{(2dn+n)\times n}\to\R^{(2dn+n)\times n}$ & Gathering SA (Lemma~\ref{lem:sa-gather}) \\
$\T$ & $\R^{d\times n}\to\R^{d\times n}$ & Converted Transformer, length $K=1$ (Lemma~\ref{lem:fnn-to-transformer}) \\
$\T_\varepsilon^{\mathrm{fp}}$ & $\R^{d\times n}\to\R^{d\times n}$ & Finite-precision Transformer with direct truncation (Theorem~\ref{thm:finite-precision-main}) \\
$\T_\varepsilon^{(\rho,\mathrm{fp})}$ & $\R^{d\times n}\to\R^{d\times n}$ & Finite-precision Transformer with coefficient contraction (Corollary~\ref{cor:regularity-quantization}) \\
$\F_{\mathrm{post}}=\F_{FF}^{(1)}$ & $\R^{(2dn+n)\times n}\to\R^{d\times n}$ & Post-attention feedforward block (Lemma~\ref{lem:post-block}) \\
\addlinespace
\multicolumn{3}{@{}l}{\textbf{Self-attention weights (Lemma~\ref{lem:sa-gather})}}\\
\addlinespace
$\W_Q$, $\W_K$ & $\R^{dn\times (2dn+n)}$ & Query/Key matrices ($=\zero$) \\
$\W_V$ & $\R^{dn\times (2dn+n)}$ & Value matrix, entries in $\{0,1\}$ \\
$\W_O$ & $\R^{(2dn+n)\times dn}$ & Output matrix, entries in $\{0,1\}$ \\
\addlinespace
\multicolumn{3}{@{}l}{\textbf{Generalization (\S\ref{sec:generalization})}}\\
\addlinespace
$\mathcal{F}$ & finite set & Data-independent function class in Theorem~\ref{thm:finite-class-oracle} \\
$\T_{\vartheta,Q}$ & $\R^{d\times n}\to\R^{d\times n}$ & Transformer parameterized by internal configuration $\vartheta$ and output matrix $Q$ (\S\ref{sec:generalization}, \eqref{eq:hyp-class}; \S\ref{sec:variable-hidden}) \\
$\mathcal{T}_{N,s}$ & finite set & Clipped structured finite-precision Transformer class $\{\Pi_A\circ\T_{\vartheta,Q}\}$ (\S\ref{sec:generalization}, \eqref{eq:hyp-class}) \\
$\vartheta$; $\vartheta_N^\star$ & $\in\mathcal{P}_{N,s}$ & Internal parameter configuration and constructive choice (\S\ref{sec:generalization}, \S\ref{sec:variable-hidden}) \\
$\mathcal{P}_{N,s}$ & finite set & Finite set of allowable internal parameter configurations (\S\ref{sec:generalization}, \eqref{eq:hyp-class}; \S\ref{sec:variable-hidden}) \\
$Q$; $Q^\star$ & $\mathcal{D}_s(L)^{D\times G_N}$ & Discrete output matrix and truncated constructive matrix (\S\ref{sec:generalization}, Lemma~\ref{lem:quant-stability}) \\
$\mathsf Q_s$ & $\R\to 2^{-s}\mathbb Z$ & Deterministic dyadic quantizer truncating toward zero, \eqref{eq:dyadic-quantizer} \\
$\mathcal{D}_s(R)$ & $\subset[-R,R]$ & Fixed-point codebook $2^{-s}\mathbb Z\cap[-R,R]$ (\S\ref{sec:dyadic-quant}, \eqref{eq:dyadic-codebook}) \\
$N_m, s_m$ & $\N_+, \N_+$ & Balanced grid resolution and fractional-bit count schedules (Theorem~\ref{thm:variable-hidden}) \\
$G_{N_m}$ & $\N_+$ & Grid cardinality $(N_m+1)^D$ \\
$\mathcal{M}_N$, $|\mathcal{M}_N|$ & set, $\N$ & Support of nonzero hidden MLP weights, and its cardinality (\S\ref{sec:generalization}, \S\ref{sec:variable-hidden}) \\
$M_{\mathrm{bias},N}$ & $\N$ & Number of first-layer grid biases (\S\ref{sec:variable-hidden}) \\
$\Pi_A$ & $\R\to[-A,A]$ & Componentwise clipping map with $A=\lceil L\rceil$ (\S\ref{sec:generalization}, \S\ref{sec:variable-hidden}) \\
$\T^*$; $\T^\star$ & $\in\mathcal{F}$; $\in\mathcal{T}_{N_m,s_m}$ &  Reference predictor in $\mathcal{F}$; constructive quantized approximant $\Pi_A\circ\T_{\vartheta_{N_m}^\star,Q_m^\star}$ (Theorem~\ref{thm:finite-class-oracle}, \S\ref{sec:variable-hidden}) \\
$\T_{N,Q^\star}$ & $\R^{d\times n}\to\R^{d\times n}$ & Constructive Transformer with truncated output coefficients (Lemma~\ref{lem:quant-stability}) \\
$\hat\T_m$ & $\in\mathcal{T}_{N_m,s_m}$ & Empirical risk minimizer over the finite-grid Transformer class (Theorem~\ref{thm:variable-hidden}) \\
$\|\cdot\|_{L^2(P_{\X})}$ & seminorm & Population $L^2(P_{\X})$ seminorm \\
$\|\cdot\|_m$; $\langle\cdot,\cdot\rangle_m$ & seminorm; bilinear form & Empirical $L^2$ seminorm and inner product (\S\ref{app:stat-setup}) \\
$\boldsymbol{f}_0$ & $[0,1]^{d\times n}\to\R^{d\times n}$ & True regression function \\
$\boldsymbol{\xi}_i$ & $\R^{d\times n}$ & Noise matrix, sub-Gaussian($\sigma^2$) \\
$\sigma^2$ & $[0,\infty)$ & Conditional sub-Gaussian parameter \\
\bottomrule

\end{longtable}
\endgroup

\section{Theoretical Background}\label{app:positioning}

\subsection{\texorpdfstring{The Hong--Kratsios (2024) approximation and its parameter realization}{Hong and Kratsios (2024) Approximation and its Parameter Realization}}\label{sec:external}

\subsubsection{The interpolant and its regularity}
For a scalar target $f:[0,1]^D\to\R$ and $N\in\N_+$, recall the Kuhn hat functions $\{h_{k,N}\}_{k=1}^{G_N}$ and the  continuous piecewise-affine interpolant $\Phi(\boldsymbol x)=\sum_{k=1}^{G_N}f(\boldsymbol v_k)h_{k,N}(\boldsymbol x)$ on $[0,1]^D$ from Section~\ref{sec:preliminaries}. \citet[Theorem~4.1]{hong2024bridging} establishes that this canonical interpolant preserves the prescribed $\ell^1$-modulus of regularity of $f$ and can be realized by a ReLU MLP with the explicit structural bounds restated below.

\begin{theorem}[{\citealp[Theorem~4.1]{hong2024bridging}}]\label{thm:hk}
Let $f:[0,1]^D\to\R$ and let $\omega:[0,D]\to[0,\infty)$ be a modulus of regularity for $f$ with respect to the $\ell^1$ metric, in the sense of Definition~\ref{def:modulus}. For any $N\in\N_+$, there exists a ReLU MLP $\Phi:\R^D\to\R$ represented by $\Delta$ affine maps, with $\Delta-1\le\lceil\log_2 D\rceil+4$, width at most $8D(N+1)^D$, and at most $16D(N+1)^D$ nonzero parameters, such that
\begin{equation*}
\norm{f-\Phi}_{L^{\infty}([0,1]^D)} \le \omega\!\left(\frac{D}{2N}\right),
\end{equation*}
and $\Phi$ interpolates $f$ on the uniform grid $\{0,\frac{1}{N},\dots,1\}^D$. The same $\omega$ is a modulus of regularity for $\Phi$ on $[0,1]^D$ with respect to the same $\ell^1$ metric.
\end{theorem}

We call the ReLU realization specified below a \emph{Kuhn-triangulation MLP}.
We use $\Delta$ for its number of affine maps and $W$ for its hidden width.
The network is defined on $\R^D$, while the interpolation and regularity
guarantees above concern its restriction to $[0,1]^D$.

\subsubsection{Input scaling and stored parameters}
To characterize the network parameters, we first construct the hat-function network on the integer grid $\{0,\ldots,N\}^D$, denoted by $\widetilde\Phi:\R^D\to\R$.
Evaluating $\widetilde\Phi$ at $\boldsymbol z=N\boldsymbol x$ yields the desired interpolant on
$[0,1]^D$. Decoupling this input scaling ensures that the first-layer weights
belong to a fixed finite set. 

\begin{proposition}[Parameter Realization of the HK Approximant]\label{prop:hk-params}
The interpolant supplied by Theorem~\ref{thm:hk} admits the integer-grid realization
\[
\widetilde\Phi(\boldsymbol z)=\W^{(\Delta)}\sigma_R(\cdots\sigma_R(\W^{(1)}\boldsymbol z+\boldsymbol b^{(1)})\cdots)+\boldsymbol b^{(\Delta)},
\]
with $\Phi(\boldsymbol x)=\widetilde\Phi(N\boldsymbol x)$, the same depth and width upper bounds as in that theorem, and $\mathcal O(DG_N)$ nonzero parameters, where $G_N=(N+1)^D$. In this realization:
\begin{enumerate}
    \item[(i)] $\W^{(\Delta)}$ consists of the target samples $f(\boldsymbol v_k)$ on the $N$-grid in $[0,1]^D$. All hidden weight matrices and all biases are target-independent.
    \item[(ii)] The HK penultimate hidden layer has $\boldsymbol b^{(\Delta-1)}=\one_{G_N \times 1}$, the intermediate comparison layers have $\boldsymbol b^{(l)}=\zero$ for $2\le l\le\Delta-2$, and the final linear combination has $\boldsymbol b^{(\Delta)}=\zero$.
    \item[(iii)] For $l=2,\ldots,\Delta-1$, $\W^{(l)}_{i,j}\in\{0,\pm1/2\}$.
    \item[(iv)] $\W^{(1)}_{ij}\in\{0,\pm1\}$, $\max_{i,j}|\W^{(\Delta)}_{ij}|\le\max_k|f(\boldsymbol v_k)|$, and the first-layer bias vector $\boldsymbol b^{(1)}$ has dimension $2DG_N$ for $D\ge2$ (and $4G_N$ for $D=1$), with all entries being integer grid coordinates of magnitude at most $N$.
\end{enumerate}
\end{proposition}

\begin{proof}
Theorem~4.1 of \citet{hong2024bridging} supplies the interpolation and
regularity guarantees. We now describe a realization of the same
interpolant with the stated parameter values, using the source's explicit
formulas \citep[v4, Eqs.~(7.15)--(7.16), pp.~46--47]{hong2024bridging}.

\noindent\emph{Computing a single hat function.}
For an integer grid vertex $\boldsymbol y$, the integer-grid hat function is
\[
\hat h_{\boldsymbol y}(\boldsymbol z)=
\sigma_R\!\left(1-
\max_{i:\,y_i\ {\rm even}}|z_i-y_i|-
\max_{i:\,y_i\ {\rm odd}}|z_i-y_i|\right),
\qquad \boldsymbol y\in\{0,\ldots,N\}^D,
\]
where the maximum of an empty group is zero. The two maxima group the
coordinate distances according to whether $y_i$ is even or odd.
For $\boldsymbol y=N\boldsymbol v_k$, we denote this hat function by $\hat h_k$.
The first layer computes $\sigma_R(z_i-y_i)$ and
$\sigma_R(y_i-z_i)$, whose sum is $|z_i-y_i|$. It therefore uses only weights $\W^{(1)}_{ij} \in \{0,\pm1\}$ and integer biases $b^{(1)}_r \in \{0,\pm1,\dots,\pm N\}$, with the active entries for vertex $\boldsymbol y$ taking values in $\{-y_i, y_i\}$.

\noindent\emph{Computing the maximum terms via a binary comparison tree.}
Each of the two maximum terms is computed via repeated pairwise comparisons. For two inputs $a,b$, the four ReLU features
\[
\boldsymbol u(a,b)=
\left(
\sigma_R\!\left(\tfrac{a+b}{2}\right),
\sigma_R\!\left(\tfrac{-a-b}{2}\right),
\sigma_R\!\left(\tfrac{a-b}{2}\right),
\sigma_R\!\left(\tfrac{-a+b}{2}\right)
\right)
\]
satisfy $\max\{a,b\}=u_1-u_2+u_3+u_4$.
Put $\kappa=\lceil\log_2D\rceil$. For $D\ge2$, arrange the comparisons
in a balanced binary tree for each parity group, padding the leaves with zeros to
$2^\kappa$ leaves. This preserves the maximum because the leaf values are nonnegative.
The first comparison takes the Layer-$1$ absolute-value sums as inputs, and each later
comparison takes the four-feature sums. Since the two inputs occupy disjoint channels,
the coefficients do not overlap or accumulate into integers, so the substitution
produces only weights $\W^{(l)}_{ij}\in\{0,\pm1/2\}$ and zero biases $\boldsymbol b^{(l)}=\zero$.

\noindent\emph{Constructing the hat function with half-weights.}
The outer ReLU subtracts the two maxima from $1$, so its bias must be $+1$.
Directly feeding the final comparison features into this outer ReLU would require
coefficients in $\{\pm1\}$, violating the target set $\{0,\pm1/2\}$. To avoid this
without adding a layer, duplicate each feature in the last comparison layer by copying
its affine row and bias. A feature $u$ that would contribute to the hat function with
coefficient $c\in\{0,\pm1\}$ is then represented by two identical copies, each with
coefficient $c/2$; the identity $(c/2)u+(c/2)u=cu$ preserves the hat function without adding a layer.

For $D=1$, no comparison tree is needed: duplicate the two first-layer features and use
four weights $-1/2$ with bias $+1$ to obtain $\sigma_R(1-|z_1-y_1|)$.

The unit bias is present in the source's Eq.~(7.16) and its count of $2D+1$ bias entries
per hat function before Eq.~(7.20), p.~48. We retain this bias from the explicit
construction, despite the zero-intermediate-bias statement in Proposition~4.1(ii) of
\citet{hong2024bridging}. This establishes statements~(ii) and~(iii) of
Proposition~\ref{prop:hk-params}.

\noindent\emph{Layer-by-layer architecture.}
Table~\ref{tab:hk-layer-blueprint} summarizes the layer-by-layer structure of the scalar integer-grid network $\widetilde\Phi:\R^D\to\R$.

\begin{table}[h!]
\centering
\small
\renewcommand{\arraystretch}{1.2}
\setlength{\tabcolsep}{2.5pt}
\caption{Layer-by-layer architecture of the scalar Kuhn-triangulation MLP $\widetilde\Phi$.}\label{tab:hk-layer-blueprint}
\begin{tabular}{@{}c p{0.26\linewidth} p{0.22\linewidth} p{0.17\linewidth} p{0.17\linewidth}@{}}
\toprule
\textbf{Layer} & \textbf{Function / Operation} & \textbf{Width Bound} & \textbf{Weight Set} & \textbf{Bias Set} \\
\midrule
$0$ & Input state $\boldsymbol{z}\in\R^D$ & $D$ & --- & --- \\
\addlinespace[2pt]
\multicolumn{5}{@{}l}{\emph{Case $D\ge 2$ ($\kappa=\lceil\log_2 D\rceil \ge 1$):}}\\
$1$ & Differences $\sigma_R(\pm(z_i-y_i))$ & $\le 2DG_N$ & $\{0,\pm1\}$ & $\{0,\pm1,\dots,\pm N\}$ \\
$2 \dots \kappa$ & Comparison trees & $\le 8DG_N$ & $\{0,\pm1/2\}$ & $\{0\}$ \\
$\kappa+1$ & Terminal comparison \& duplication & \mbox{$\le 16G_N$} $\le 8DG_N$ & $\{0,\pm1/2\}$ & $\{0\}$ \\
\addlinespace[2pt]
\multicolumn{5}{@{}l}{\emph{Case $D=1$ ($\kappa=0$):}}\\
$1$ & Differences \& intra-layer duplication & $4G_N$ & $\{0,\pm1\}$ & $\{0,\pm1,\dots,\pm N\}$ \\
\addlinespace[2pt]
\multicolumn{5}{@{}l}{\emph{Common terminal stages:}}\\
$\kappa+2$ & Hat basis evaluation: $\hat h_k(\boldsymbol z)$ & $G_N$ & $\{0,\pm1/2\}$ & $\{+1\}$ \\
$\Delta=\kappa+3$ & Output $\sum_k W_k^{(\Delta)}\hat h_k(\boldsymbol{z})$ & $1$ & $\{f(\boldsymbol{v}_k)\}_{k=1}^{G_N}$ & $\{0\}$ \\
\bottomrule
\end{tabular}
\end{table}

\noindent\emph{Network size and output.}
For $D\ge2$, the two comparison trees have width at most
$4\cdot2^\kappa<8D$ per hat subnetwork before duplication. Their duplicated final
comparison layer has at most $16\le8D$ features per hat subnetwork. For $D=1$, the first
layer has four features per hat function. The hidden depth is at most $\kappa+2$, within
the bound of Theorem~\ref{thm:hk}.
Before duplication, each hat subnetwork uses $\mathcal O(D)$ tree nodes, each with at most four features
and at most eight incoming entries per feature after substitution.
Incomplete or empty parity groups (which have maximum zero) are padded with inactive zero leaves to $2^\kappa$ positions, depth-aligning all $G_N$ subnetworks without corrupting active signals.
Computing all $G_N$ hat functions in parallel gives maximum hidden width $W\le 8DG_N$
and $\mathcal O(DG_N)$ nonzeros, including terminal duplication and the unit biases.

Finally, the output layer forms a linear combination of the hat functions with scalar coefficients
$W_k^{(\Delta)}=f(\boldsymbol v_k)$ and no additive constant. This gives (i) and the zero output bias in (ii).
All preceding weights and biases depend solely on $(D,N)$.
The first layer contains at most $2D$ bias entries per hat subnetwork for $D\ge2$, or four after
duplication for $D=1$, establishing the dimension counts in (iv).
\end{proof}

\subsubsection{Vector-valued stacking convention}
For a target $\boldsymbol f$ with flattened scalar components
$(f_r)_{r=1}^D$, compute the hat functions once and use one output-coefficient row
for each component. Write
$\hat{\boldsymbol h}(\boldsymbol z)\coloneqq
(\hat h_1(\boldsymbol z),\ldots,\hat h_{G_N}(\boldsymbol z))^\top$
for the shared integer-grid hat vector on $[0,N]^D$.
Stacking the output rows of the scalar network gives the global ReLU MLP
$\widetilde{\boldsymbol\Phi}=(\widetilde\Phi_r)_{r=1}^D:
\R^D\to\R^D$. On $[0,N]^D$, it satisfies
\[
\widetilde{\boldsymbol\Phi}(\boldsymbol z)
=\W^{(\Delta)}\hat{\boldsymbol h}(\boldsymbol z),
\qquad
\W^{(\Delta)}_{r,k}=f_r(\boldsymbol v_k),
\]
where $\W^{(\Delta)}\in\R^{D\times G_N}$ is the matrix of sampled target
values. This is the \emph{vector-valued integer-grid Kuhn-triangulation MLP}
used in Appendix~\ref{sec:conversion}.

Define the global final-domain map
$\boldsymbol\Phi=(\Phi_r)_{r=1}^D:\R^D\to\R^D$ by
$\boldsymbol\Phi(\boldsymbol x)\coloneqq
\widetilde{\boldsymbol\Phi}(N\boldsymbol x)$.
For $\boldsymbol x\in[0,1]^D$, set
$h_{k,N}(\boldsymbol x)\coloneqq\hat h_k(N\boldsymbol x)$ and
$\boldsymbol h_N(\boldsymbol x)\coloneqq
(h_{1,N}(\boldsymbol x),\ldots,h_{G_N,N}(\boldsymbol x))^\top$.
Then $\boldsymbol\Phi(\boldsymbol x)=\W^{(\Delta)}\boldsymbol h_N(\boldsymbol x)$
on $[0,1]^D$. Both hat vectors are nonnegative partitions of unity on
their respective cubes. All components share the same hidden layers,
so only the output-coefficient matrix depends on the target.

\section{FNN-to-Transformer Conversion}\label{sec:conversion}

We prove the conversion by refining Lemma~8 of \citet{lai2026standard}.
The proof has three steps:
Lemma~\ref{lem:ff1} diagonalizes the token entries,
Lemma~\ref{lem:sa-gather} gathers them, and Lemma~\ref{lem:post-block}
combines scaling, MLP evaluation, and output routing. Their composition in
Lemma~\ref{lem:fnn-to-transformer} preserves the hidden MLP weight sets,
performs scaling and redistribution inside the architecture, and inherits the
MLP modulus exactly (Remark~\ref{rem:regularity}).
Proposition~\ref{prop:bit-share} collects the remaining parameter families.

\subsection{Augmented Input and Diagonalization}

Given an input matrix $\X\in[0,1]^{d\times n}$, define the \emph{augmented input} $\widetilde{\X}\in\R^{(d+n)\times n}$ as
\begin{equation}\label{eq:augmented}
\widetilde{\X} \coloneqq \begin{pmatrix}
\X \\ \I_n
\end{pmatrix}.
\end{equation}
The embedding $\F_{EB}:\R^{d\times n}\to\R^{(d+n)\times n}$ given by $\F_{EB}(\X)\coloneqq\widetilde{\X}$ is realized by
\begin{equation}\label{eq:embedding}
\W_{EB} = \begin{pmatrix}\I_d \\ \zero_{n\times d}\end{pmatrix}\in\R^{(d+n)\times d},\qquad
\boldsymbol{B}_{EB} = \begin{pmatrix}\zero_{d\times n} \\ \I_n\end{pmatrix}\in\R^{(d+n)\times n}.
\end{equation}
Its entries lie in $\{0,1\}$, $B_{EB}=1$, and its stored nonzero count is $M_{EB}=\operatorname{nnz}(\W_{EB})+\operatorname{nnz}(\boldsymbol{B}_{EB})=d+n=\mathcal{O}(D)$.
The lower block $\I_n$ is a fixed one-hot positional code carried in $n$ auxiliary channels: the $j$-th token carries the $j$-th column of $\I_n$, which is the $j$-th standard basis vector in $\R^n$. Thus this block plays the role of a positional embedding, appended along the feature dimension rather than added to $\X$ as in \citet{Yun2020Are}, and supplied by the fixed token-indexed matrix $\boldsymbol{B}_{EB}$ in~\eqref{eq:embedding}.

This appended auxiliary-coordinate construction is adapted from Lemma~8 of \citet{lai2026standard}, whose corresponding auxiliary block is $\I_n-\one_{n\times n}$. We use $\I_n$ so that the carried code is nonnegative and passes through the ReLU layers unchanged; the added all-one offset is compensated by the $-1$ biases in the diagonalization block below.

\begin{lemma}[Diagonalization Block]\label{lem:ff1}
There exists a feedforward block $\F_{FF,1}$ of depth $2$ and width $2dn+n$, mapping $\R^{(d+n)\times n}\to\R^{(2dn+n)\times n}$, with all weights in $\{0,1\}$ and all biases in $\{0,-1\}$, such that for any $\X\in[0,1]^{d\times n}$,
\begin{equation}\label{eq:ff1-output}
\F_{FF,1}(\widetilde{\X}) = \begin{pmatrix}
\diag(x_{11},x_{12},\dots,x_{1n})\\
\diag(x_{21},x_{22},\dots,x_{2n})\\
\vdots\\
\diag(x_{d1},x_{d2},\dots,x_{dn})\\
\I_n\\
\zero_{dn\times n}
\end{pmatrix}\in\R^{(2dn+n)\times n},
\end{equation}
where $\diag(x_{i1},\dots,x_{in})$ is the $n\times n$ diagonal matrix with $x_{ij}$ in position $(j,j)$.
\end{lemma}

\begin{proof}
Define the first-layer weights $\W_1\in\R^{(2dn+n)\times(d+n)}$ by the following block structure. For each feature dimension $i\in[d]$ and each position index $j\in[n]$, let the output row $r=(i-1)n+j$ (within the first $dn$ rows) be:
\begin{equation*}
(\W_1)_{r,\,:} \coloneqq \bigl[\,\underbrace{0\;\cdots\;0\;1\;0\;\cdots\;0}_{d\text{ columns (position }i\text{ is }1)}\;\big|\;
\underbrace{0\;\cdots\;0\;1\;0\;\cdots\;0}_{n\text{ columns (position }j\text{ is }1)}\,\bigr],
\qquad b_r \coloneqq -1.
\end{equation*}
The next $n$ rows form $[\zero_{n \times d} \quad \I_n]$ with bias $0$. They copy the positional-code block $\I_n$ exactly. The bottom $dn$ rows of $\boldsymbol{W}_1$ are all zeros. Set the remaining biases to $0$.

For column $q$ of $\widetilde{\X}$, the pre-activation at row $r=(i-1)n+j$ is:
\begin{equation*}
(\W_1\widetilde{\X})_{r,q} + b_r = 1\cdot x_{iq} + 1\cdot (\I_n)_{jq} - 1 = x_{iq} + [\mathbf{1}_{j=q} - 1] = \begin{cases}
x_{iq}, & j=q,\\
x_{iq}-1, & j\neq q.
\end{cases}
\end{equation*}
Since $x_{iq}\in[0,1]$, applying ReLU to this case distinction gives
\begin{equation*}
\sigma_R\bigl((\W_1\widetilde{\X})_{r,q} + b_r\bigr) = \begin{cases}
x_{iq}, & j=q,\\
0, & j\neq q.
\end{cases}
\end{equation*}
Thus for each feature $i$, the $n$ rows indexed by $(i-1)n+1$ through $i\cdot n$ form exactly $\diag(x_{i1},\dots,x_{in})$. The positional-code rows pass through the ReLU unchanged since $(\I_n)_{jq}\in\{0,1\}$ is nonnegative. The second layer $\W_2=\I_{2dn+n}$ (all entries in $\{0,1\}$) with $\boldsymbol{b}_2=\zero$ preserves this output. The depth is $2$, the width is $2dn+n$, all weights are in $\{0,1\}$, and all biases are in $\{0,-1\}$.
\end{proof}

\subsection{Token Gathering via Self-Attention}

Attention reads the diagonalized input in the top $dn$ rows of the
$(2dn+n)\times n$ state and writes its uniform aggregate into the bottom
$dn$ rows. The skip connection preserves the middle $n$ rows containing
$\I_n$ for position-specific routing.

\begin{lemma}[Gathering Self-Attention]\label{lem:sa-gather}
There exists a self-attention layer $\F_{SA}$ mapping from $\R^{(2dn+n)\times n}$ to $\R^{(2dn+n)\times n}$, with $1$ head of size $dn$ and all weight entries in $\{0,1\}$, such that for $\Z=\F_{FF,1}(\widetilde{\X})$ as in~\eqref{eq:ff1-output},
\begin{equation}\label{eq:sa-output}
\F_{SA}(\Z) = \begin{pmatrix}
\diag(x_{11},\dots,x_{1n})\\
\vdots\\
\diag(x_{d1},\dots,x_{dn})\\
\I_n\\
\displaystyle\frac{1}{n}\,\X^{\flt}\one_{1\times n}
\end{pmatrix}\in\R^{(2dn+n)\times n}.
\end{equation}
\end{lemma}

\begin{proof}
Choose the self-attention parameters as follows:
\begin{equation*}
\begin{aligned}
\W_Q &\coloneqq \zero_{dn\times (2dn+n)}, \qquad
\W_K \coloneqq \zero_{dn\times (2dn+n)},\\
\W_V &\coloneqq \begin{pmatrix} \I_{dn} & \zero_{dn\times (dn+n)} \end{pmatrix}\in\R^{dn\times (2dn+n)},\\
\W_O &\coloneqq \begin{pmatrix} \zero_{dn\times dn} \\ \zero_{n\times dn} \\ \I_{dn} \end{pmatrix}\in\R^{(2dn+n)\times dn}.
\end{aligned}
\end{equation*}

With $\W_K=\W_Q=\zero$, the attention score matrix is identically zero, so the softmax is uniform:
\begin{equation*}
\sigma_S(\Z^{\top}\W_K^{\top}\W_Q\Z) = \sigma_S(\zero_{n\times n}) = \frac{1}{n}\one_{n\times n}.
\end{equation*}
Thus uniform averaging gathers the diagonalized entries into the flattened vector.
The attention output before the skip connection is:
\begin{align*}
\W_O\W_V\Z\,\sigma_S(\cdots)
&= \begin{pmatrix} \zero_{dn\times dn} \\ \zero_{n\times dn} \\ \I_{dn} \end{pmatrix}
\begin{pmatrix} \I_{dn} & \zero_{dn\times (dn+n)} \end{pmatrix}
\begin{pmatrix} \diag(\X) \\ \I_n \\ \zero_{dn\times n} \end{pmatrix}
\cdot \frac{1}{n}\one_{n\times n} \nonumber\\
&= \begin{pmatrix} \zero_{dn\times n} \\ \zero_{n\times n} \\ \displaystyle\frac{1}{n}\diag(\X)\one_{n\times n} \end{pmatrix}.
\end{align*}
By definition, the block matrix $\diag(\X)$ consists of diagonal blocks $\diag(\X_{i,:})$ for each row $i \in [d]$. Right-multiplying by the all-ones vector $\mathbf{1}_{n\times1}$ sums each row block, which recovers the row-major flattening $\X^{\flt}$:
\begin{equation*}
    \diag(\X) \mathbf{1}_{n\times1}
    = \begin{pmatrix}
        \diag(\X_{1,:}) \\
        \diag(\X_{2,:}) \\
        \vdots \\
        \diag(\X_{d,:})
    \end{pmatrix} \mathbf{1}_{n\times1}
    = \begin{pmatrix}
        \X_{1,:}^\top \\
        \X_{2,:}^\top \\
        \vdots \\
        \X_{d,:}^\top
    \end{pmatrix}
    = \X^{\flt}.
\end{equation*}
Multiplying by the all-ones matrix $\one_{n\times n} = \mathbf{1}_{n\times1} \one_{1\times n}$ then immediately yields $\diag(\X)\one_{n\times n} = (\diag(\X)\mathbf{1}_{n\times1})\one_{1\times n} = \X^{\flt}\one_{1\times n}$. Adding the skip connection $\Z$, which has the diagonal blocks in the top $dn$ rows and the positional code $\I_n$ in the middle $n$ rows, gives~\eqref{eq:sa-output}.
\end{proof}

For the block-index notation of the general Transformer definition, set
$\F_{FF}^{(0)}\coloneqq\F_{FF,1}$,
$\F_{SA}^{(1)}\coloneqq\F_{SA}$. The subscripted or descriptive names are used in the local construction and the block-indexed names in the length-one architecture.

\begin{remark}\label{rem:n-factor}
The factor $1/n$ in the bottom block of~\eqref{eq:sa-output} arises from the uniform softmax averaging. \citet{lai2026standard} compensate for this factor by setting $(\W_O)_{dn+1:2dn,\,:}=n\I_{dn}$, which introduces a factor $n$ in the self-attention parameters. We instead correct this factor by the scaling layer of the post-attention block below, keeping all self-attention weights in $\{0,1\}$ and all stored HK hidden MLP weight matrices unchanged.
\end{remark}

\subsection{The Post-Attention Block: Scaling, MLP Evaluation, and Output Routing}
The gathered state in~\eqref{eq:sa-output} provides every token with the scaled flattened input $\X^{\flt}/n$ alongside a positional code $\I_n$. The post-attention block $\F_{\mathrm{post}}$ scales this vector back to $N\X^{\flt}$, evaluates the Kuhn-triangulation MLP, and assembles its flattened $D$-dimensional output into a $d\times n$ matrix.

\begin{lemma}[Closed Post-Attention Realization]\label{lem:post-block}
Let $\widetilde{\boldsymbol{\Phi}}=(\widetilde\Phi_r)_{r=1}^D:\R^{D}\to\R^{D}$ be the global vector-valued integer-grid Kuhn-triangulation MLP specified by the stacking convention in Section~\ref{sec:external}, whose restriction to $[0,N]^D$ has penultimate Kuhn-hat representation $\hat{\boldsymbol{h}}$, represented by $\Delta$ affine maps and with width $W$, and suppose $\|\widetilde{\boldsymbol{\Phi}}(N\boldsymbol{x})\|_{\ell^\infty}\le L$ for $\boldsymbol{x}\in[0,1]^D$.
Then there exists a feedforward block $\F_{\mathrm{post}}$ of affine-map depth $\Delta+2$ and width $\max\{W+n,\,D+n\}$ such that, for the gathered state~\eqref{eq:sa-output}, the length-$1$, single-head Transformer $\T \coloneqq \F_{\mathrm{post}}\circ\F_{SA}^{(1)}\circ\F_{FF}^{(0)}\circ\F_{EB}$ satisfies, for all $\X\in[0,1]^{d\times n}$,
\begin{equation}\label{eq:closed-identity}
[\T(\X)]_{p,q} = \widetilde\Phi_{(p-1)n+q}\bigl(N\X^{\flt}\bigr),\qquad p\in[d],\,q\in[n],
\end{equation}
exactly, computed inside the architecture.
\end{lemma}

\begin{proof}
The proof constructs the feedforward block $\F_{\mathrm{post}}$ in three stages. The key invariant is that the upper block computes the hidden MLP state replicated across all tokens, while the lower block acts as an identity channel carrying the positional code $\I_n$.

\noindent\textbf{Step 1: Scaling.} With $c=nN$, the first affine layer extracts and scales the gathered attention output~\eqref{eq:sa-output} via a $(D+n)\times(2D+n)$ block matrix, discarding the redundant top $D$ diagonal channels. Since all inputs are nonnegative, the ReLU acts as the identity:
\[
\boldsymbol{\Psi}^{(0)} =
\begin{pmatrix} \zero_{D\times D} & \zero_{D\times n} & c \I_D \\ \zero_{n\times D} & \I_n & \zero_{n\times D} \end{pmatrix}
\begin{pmatrix} \diag(\X) \\ \I_n \\ \frac{1}{n}\X^{\flt}\one_{1\times n} \end{pmatrix}
= \begin{pmatrix}N\X^{\flt}\one_{1\times n}\\ \I_n\end{pmatrix}.
\]

\noindent\textbf{Step 2: Shared MLP evaluation.} Write $h^{(0)}(\boldsymbol z)\coloneqq\boldsymbol z$ and $h^{(\ell)}(\boldsymbol z) \coloneqq \sigma_R\bigl(\W^{(\ell)}h^{(\ell-1)}(\boldsymbol z)+\boldsymbol b^{(\ell)}\bigr)$ for $1\le\ell\le\Delta-1$, so that $h^{(\Delta-1)}=\hat{\boldsymbol h}$ and $\widetilde{\boldsymbol\Phi}(\boldsymbol z)=\W^{(\Delta)}\hat{\boldsymbol h}(\boldsymbol z)$.
The next $\Delta-1$ layers augment the MLP weights with an identity block:
\[
\boldsymbol{\Psi}^{(\ell)}=
\sigma_R\!\left(
\begin{pmatrix}\W^{(\ell)} & \zero \\ \zero & \I_n\end{pmatrix}\boldsymbol{\Psi}^{(\ell-1)}+
\begin{pmatrix}\boldsymbol b^{(\ell)}\\\zero_n\end{pmatrix}\one_{1\times n}
\right)
=\begin{pmatrix}h^{(\ell)}(N\X^{\flt})\one_{1\times n}\\\I_n\end{pmatrix}.
\]
This block matrix multiplication identically propagates the shared hidden state in the top block and the positional code in the bottom block.

\noindent\textbf{Step 3: Position-gated routing.} We now route the $D=dn$ dimensional shared MLP output $\widetilde{\boldsymbol{\Phi}}(N\X^{\flt})$ into the correct $d\times n$ matrix format. To make the token-routing explicit, we define the broadcasted positional code $\mathbf{P} \in \R^{D\times n}$ (stacking $d$ copies of $\I_n$) and the block-summation matrix $\mathbf{S} \in \R^{d\times D}$:
\[
\mathbf{P} \coloneqq \begin{pmatrix} \I_n \\ \I_n \\ \vdots \\ \I_n \end{pmatrix}, \qquad
\mathbf{S} \coloneqq \begin{pmatrix} \one_{1\times n} & \zero & \cdots & \zero \\ \zero & \one_{1\times n} & \cdots & \zero \\ \vdots & \vdots & \ddots & \vdots \\ \zero & \zero & \cdots & \one_{1\times n} \end{pmatrix}.
\]

Setting $A\coloneqq\lceil L\rceil$, the Transformer gating affine layer computes a gated matrix $\boldsymbol{\Psi}^{(\Delta)} \in \R^{D \times n}$. It applies the HK MLP output coefficients to the hidden state and uses $\mathbf{P}$ as a ReLU-based logical gate:
\[
\boldsymbol{\Psi}^{(\Delta)} =
\sigma_R\!\left(
\begin{pmatrix}\W^{(\Delta)} & 2A\,\mathbf{P}\end{pmatrix}
\boldsymbol{\Psi}^{(\Delta-1)} - A\one_{D\times n}
\right).
\]
To see how this exactly zeroes out invalid coordinates, consider column $q$ of $\boldsymbol{\Psi}^{(\Delta)}$. For row $r = (i-1)n+j$ (where $i \in [d]$ and $j \in [n]$), the pre-activation is:
\begin{align*}
\left(\W^{(\Delta)}\hat{\boldsymbol{h}}(N\X^{\flt})\right)_r + 2A\cdot \mathbf{P}_{r,q} - A
&= \widetilde{\Phi}_r(N\X^{\flt}) + 2A\cdot(\I_n)_{jq} - A \\
&= \widetilde{\Phi}_r(N\X^{\flt}) + A[2\cdot\mathbf{1}_{j=q} - 1] \\
&= \begin{cases}
\widetilde{\Phi}_r(N\X^{\flt}) + A, & j=q,\\
\widetilde{\Phi}_r(N\X^{\flt}) - A, & j\neq q.
\end{cases}
\end{align*}
Because $\|\widetilde{\boldsymbol{\Phi}}(N\X^{\flt})\|_{\ell^\infty} \le L \le A$ for $\X\in[0,1]^{d\times n}$, applying the ReLU $\sigma_R$ exactly preserves the values at the target token positions and outputs $0$ otherwise:
\begin{equation}
\label{eq:gated-output}
\boldsymbol{\Psi}^{(\Delta)}_{r,q} = \begin{cases}
\widetilde{\Phi}_r(N\X^{\flt}) + A, & j=q,\\
0, & j\neq q.
\end{cases}
\end{equation}

Finally, the terminal affine map redistributes these entries into the $d \times n$ output and removes the offset $A$:
\[
\T(\X) = \mathbf{S}\boldsymbol{\Psi}^{(\Delta)} - A\one_{d\times n} \in \R^{d \times n}.
\]
The block-diagonal structure of $\mathbf{S}$ sums each $n$-dimensional block along the columns of $\boldsymbol{\Psi}^{(\Delta)}$. For column $q$ and feature row $p \in [d]$, this sum extracts the single non-zero entry where $j=q$:
\[
[\T(\X)]_{p,q} = \sum_{j=1}^n \boldsymbol{\Psi}^{(\Delta)}_{(p-1)n+j, q} - A = \bigl(\widetilde{\Phi}_{(p-1)n+q}(N\X^{\flt}) + A\bigr) - A = \widetilde{\Phi}_{(p-1)n+q}(N\X^{\flt}).
\]
This verifies~\eqref{eq:closed-identity}. The post-attention block uses $1+(\Delta-1)+1+1=\Delta+2$ affine maps and requires maximum width $\max\{W+n,D+n\}$.
\end{proof}

For the block-index notation of the general Transformer definition, set
$\F_{FF}^{(1)}\coloneqq\F_{\mathrm{post}}$.

\subsection{Exact Transformer Realization of the Kuhn-Triangulation MLP}
\label{subsec:Realization of the Kuhn-Triangulation MLP}
For a vector- or matrix-valued function $\boldsymbol{g}$, $\|\boldsymbol{g}\|_{L^\infty,\ell^\infty(\Omega)}\coloneqq\sup_{\X\in\Omega}\|\boldsymbol{g}(\X)\|_{\ell^\infty}$ denotes the supremum entrywise maximum norm. 
\begin{lemma}[Transformer Realization of a Kuhn-Triangulation MLP with Discrete Hidden MLP Weights]\label{lem:fnn-to-transformer}
Let $\widetilde{\boldsymbol{\Phi}}=(\widetilde\Phi_r)_{r=1}^D:\R^{D}\to\R^{D}$ be the global vector-valued integer-grid Kuhn-triangulation MLP specified by the stacking convention in Section~\ref{sec:external} for a target $\boldsymbol{f}$ on $[0,1]^{d\times n}$ ($D=dn$ components), whose restriction to $[0,N]^D$ has the stated Kuhn-triangulation representation with $\Delta$ affine maps and width $W$, and set $\boldsymbol{\Phi}=(\Phi_r)_{r=1}^D$ by $\boldsymbol{\Phi}(\boldsymbol{x})\coloneqq\widetilde{\boldsymbol{\Phi}}(N\boldsymbol{x})$, with $\|\boldsymbol{\Phi}\|_{L^\infty,\ell^\infty([0,1]^D)}\le L$. Then there exists a Transformer $\T:\R^{d\times n}\to\R^{d\times n}$ of length $K=1$ with
\begin{equation*}
\operatorname{size}(\T)
=\bigl((2,\,2D+n),\,(1,\,D),\,(\Delta+2,\,\max\{W+n,\,D+n\})\bigr)
\end{equation*}
and
\begin{equation*}
\operatorname{dim}(\T)=(d,\,d+n,\,2D+n,\,d)
\end{equation*}
such that for any $\X\in[0,1]^{d\times n}$,
\begin{equation}\label{eq:conversion-identity}
[\T(\X)]_{p,q} = \widetilde\Phi_{(p-1)n+q}\bigl(N\X^{\flt}\bigr) = \Phi_{(p-1)n+q}(\X^{\flt}),\qquad p\in[d],\,q\in[n],
\end{equation}
computed inside the architecture (no external reshaping). With $A=\lceil L\rceil$, the weight bounds are $B_{FF}=\max\{nN,2A\}$, $B_{SA}=1$, and $B_{EB}=1$. The stored hidden MLP weights retain their $\{0,\pm1\}$ and $\{0,\pm 1/2\}$ structure. The complete localization of the remaining parameter families is collected later in Proposition~\ref{prop:bit-share}.
\end{lemma}

\begin{proof}
Compose Lemmas~\ref{lem:ff1}, \ref{lem:sa-gather}, and~\ref{lem:post-block} with the embedding $\F_{EB}$ of~\eqref{eq:embedding}. This gives the stated $\operatorname{size}(\T)$ and $\operatorname{dim}(\T)$, together with identity~\eqref{eq:conversion-identity}, whose first equality is~\eqref{eq:closed-identity}. The weight bounds follow from the three component lemmas, and the hidden MLP weight sets follow from Proposition~\ref{prop:hk-params}(iii)--(iv).

Unlike \citet[Lemma~8]{lai2026standard}, which realizes a scalar ReLU network by diagonalization followed by uniform attention ($\W_Q=\W_K=\zero$) and returns the same value at every token, this construction returns a token-specific matrix output via positional gating while keeping all attention weights in $\{0,1\}$.
\end{proof}

\begin{remark}[Regularity by exact equality]\label{rem:regularity}
Because the identity of Lemma~\ref{lem:fnn-to-transformer} is an exact componentwise equality, each component $(\T)_{p,q}$ inherits the regularity properties of $\boldsymbol{x}\mapsto\Phi_{(p-1)n+q}(\boldsymbol{x})=\widetilde\Phi_{(p-1)n+q}(N\boldsymbol{x})$ without constant-factor loss. In particular, this exact realization transfers the target H\"older bound $[(\T)_{pq}]_{\lambda,1}\le L$ and the prescribed common $\ell^1$-modulus $\omega$ (Definition~\ref{def:modulus}).
\end{remark}

\section{Approximation and Stored-Precision Proofs}\label{app:precision-proofs}

\subsection{Proof of Theorem~\ref{thm:main}}

\begin{proof}
\textbf{Step 1: Vector-valued Kuhn-triangulation MLP construction and modulus preservation.}
Identify $[0,1]^{d\times n}$ with $[0,1]^{D}$ via the flattening isomorphism $\X\mapsto\X^{\flt}$. For $r=(p-1)n+q$, write $f_r\coloneqq f_{pq}$. Define the vector-valued function $\boldsymbol{f}^{\flt}:[0,1]^{D}\to\R^{D}$ whose $r$-th component is $f_r$. Each component belongs to $C^{0,\lambda}([0,1]^{D})$ with $\norm{f_r}_{C^{0,\lambda}}\le L$, admitting the $\ell^1$-H\"older modulus $\omega_H(t)=Lt^\lambda$ and the prescribed common modulus $\omega$ (Definition~\ref{def:modulus}).

We first fix the common grid parameter using the H\"older modulus $\omega_H(t)=Lt^\lambda$:
\begin{equation*}
N \coloneqq \Bigl\lceil\frac{D}{2}\Bigl(\frac{L}{\varepsilon}\Bigr)^{1/\lambda}\Bigr\rceil
= \Theta\bigl(D(L/\varepsilon)^{1/\lambda}\bigr),
\end{equation*}
chosen so that $L(D/(2N))^\lambda\le\varepsilon$. On the grid vertices $\boldsymbol{v}_1,\dots,\boldsymbol{v}_{G_N}$ of $\{0,1/N,\dots,1\}^D$ ($G_N=(N+1)^D$), the Kuhn interpolant of component $f_r$ is
\begin{equation}\label{eq:canonical-kuhn-step1}
\Phi_{r,N}(\boldsymbol{x}) = \sum_{k=1}^{G_N} f_r(\boldsymbol{v}_k) h_{k,N}(\boldsymbol{x}),
\end{equation}
where $\{h_{k,N}\}_{k=1}^{G_N}$ are the fixed Kuhn hat functions forming a continuous partition of unity affine on each Kuhn simplex. This interpolant does not depend on the modulus used to analyze it.

By Theorem~\ref{thm:hk}, using the H\"older modulus $\omega_H(t)=Lt^\lambda$ guarantees the uniform approximation error
\[
\|\Phi_{r,N}-f_r\|_{L^\infty([0,1]^D)} \le \omega_H(D/(2N)) = L(D/(2N))^\lambda \le \varepsilon,
\]
as well as the $\ell^1$-H\"older seminorm bound $[\Phi_{r,N}]_{\lambda,1}\le L$.

Because $\Phi_{r,N}$ in~\eqref{eq:canonical-kuhn-step1} is precisely this explicit continuous interpolant affine on each Kuhn simplex, \citet[Lemma~7.8]{hong2024bridging} applied to this interpolant shows that the same $\omega$ is a modulus for $\Phi_{r,N}$:
\[
|\Phi_{r,N}(\boldsymbol{x}) - \Phi_{r,N}(\boldsymbol{y})| \le \omega(\|\boldsymbol{x}-\boldsymbol{y}\|_1)
\qquad\text{for all }\boldsymbol{x},\boldsymbol{y}\in[0,1]^D.
\]

We then realize this vector-valued interpolant $\boldsymbol{\Phi}=(\Phi_{1,N},\dots,\Phi_{D,N})^\top$ as a ReLU MLP using Proposition~\ref{prop:hk-params}. By part (i) of that proposition, the hidden layers are target-independent and shared across all $D$ outputs. The nodal values are stacked in the final coefficient matrix $\W^{(\Delta)}_{r,k}=f_r(\boldsymbol{v}_k)$, which is embedded in the Transformer gating affine layer. The cited Hong--Kratsios theorem and Proposition~\ref{prop:hk-params} supply hidden-layer depth $\Delta-1\le\lceil\log_2 D\rceil+4$, width $W\le 8D(N+1)^D$, and the stated hidden MLP weight sets $\{0,\pm1\}$ and $\{0,\pm1/2\}$.

\noindent\textbf{Step 2: Closed Transformer realization.}
Let $\widetilde{\boldsymbol{\Phi}}:\R^{D}\to\R^{D}$ be the global integer-grid vector-valued HK network of Step~1, whose restriction to $[0,N]^D$ has the Kuhn-triangulation representation, so that $\boldsymbol{\Phi}(\boldsymbol{x})=\widetilde{\boldsymbol{\Phi}}(N\boldsymbol{x})$. Apply Lemma~\ref{lem:fnn-to-transformer}: this yields the Transformer
\begin{equation*}
\T_{\varepsilon}=\F_{\mathrm{post}}\circ\F_{SA}^{(1)}\circ\F_{FF}^{(0)}\circ\F_{EB}:\R^{d\times n}\to\R^{d\times n}
\end{equation*}
of length $K=1$, with $[\T_{\varepsilon}(\X)]_{p,q}=\Phi_{(p-1)n+q}(\X^{\flt})$ computed exactly inside the network for all $\X\in[0,1]^{d\times n}$. By Remark~\ref{rem:regularity}, this exact entrywise algebraic equality transfers both regularity properties to $\T_\varepsilon$: for every $p\in[d], q\in[n]$ and all $\X,\Y\in[0,1]^{d\times n}$,
\[
[(\T_{\varepsilon})_{pq}]_{\lambda,1} \le L
\qquad\text{and}\qquad
|(\T_{\varepsilon})_{pq}(\X) - (\T_{\varepsilon})_{pq}(\Y)| \le \omega\bigl(\|\X^{\flt}-\Y^{\flt}\|_1\bigr).
\]

\noindent\textbf{Step 3: Architecture and parameter counts.}
The augmented-input embedding~\eqref{eq:embedding} has stored nonzero count $M_{EB}=d+n=\mathcal{O}(D)$.

The complete dimension flow is:
\begin{equation*}
\X(\R^{d\times n}) \xrightarrow{\F_{EB}} \widetilde{\X}(\R^{(d+n)\times n})
\xrightarrow{\F_{FF}^{(0)}} \R^{(2D+n)\times n}
\xrightarrow{\F_{SA}^{(1)}} \R^{(2D+n)\times n}
\xrightarrow{\F_{\mathrm{post}}} \R^{d\times n},
\end{equation*}
consistent with $\operatorname{dim}(\T_{\varepsilon})=(d,\,d+n,\,2D+n,\,d)$ and the length $K=1$. By Step~2, $[\T_{\varepsilon}(\X)]_{p,q} = \Phi_{(p-1)n+q}(\X^{\flt})$ for $p\in[d]$, $q\in[n]$, computed inside the network (Lemma~\ref{lem:fnn-to-transformer}).

\noindent\textbf{Parameter count and size accounting.}
Lemma~\ref{lem:fnn-to-transformer} and the preceding steps give the architecture, size, and weight bounds. Proposition~\ref{prop:hk-params}(iii)--(iv) gives the hidden MLP weight sets. By Proposition~\ref{prop:hk-params}, the shared HK hidden part, including the $G_N$ unit biases in its penultimate hidden layer and terminal-feature duplication, is bounded by $\mathcal{O}\bigl(D(N+1)^D\bigr)$ stored nonzeros, while stacking its $D$ MLP output-coefficient rows contributes $D(N+1)^D$. The diagonalization, scaling, target-independent auxiliary position-gating entries, and terminal redistribution affine stages contribute $\mathcal{O}(D)$ nonzeros. In addition, each of the $\Delta-1$ augmented hidden MLP layers stores a separate positional-code block $\I_n$, contributing $M_{\mathrm{sig}}=n(\Delta-1)$. As a result,
\[
M_{FF}=\mathcal{O}\bigl(D(N+1)^D+n\Delta\bigr)
=\mathcal{O}\bigl(D(N+1)^D\bigr),
\]
because $n\le D$, $\Delta\le\lceil\log_2D\rceil+5$, and $(N+1)^D\ge2^D$. Proposition~\ref{prop:bit-share} summarizes the full parameter localization.
\end{proof}

\begin{proposition}[Parameter Families and Layerwise Representations]\label{prop:bit-share}
For the architecture of $\T_\varepsilon$ constructed in Theorem~\ref{thm:main} and its finite-precision variants, the parameter families admit the following descriptions:
\begin{center}
\small
\renewcommand{\arraystretch}{1.25}
\setlength{\tabcolsep}{3pt}
\begin{tabular}{@{}R{0.27\linewidth}R{0.20\linewidth}R{0.21\linewidth}R{0.24\linewidth}@{}}
\toprule
\textbf{Parameter Family} & \textbf{Value Set / Bound} & \textbf{Stored Nonzero Count} & \textbf{Layerwise Representation} \\
\midrule
First hidden weights $\W^{(1)}$ & $\{0,\pm1\}$ & $\le 4DG_N$ & at most $2$ code bits \\
Internal hidden weights $\W^{(l)}$ & $\{0,\pm1/2\}$ & $\mathcal{O}(DG_N)$ & at most $2$ code bits \\
Unquantized output coefficients $\W^{(\Delta)}$ \textsuperscript{*} & $[-L,L]$ & at most $DG_N$ nonzeros & no finite-bit guarantee \\
Quantized output coefficients $Q^{\mathrm{fp}}$ or $Q^{(\rho,\mathrm{fp})}$ \textsuperscript{*} & $\mathcal{D}_{s_{\mathrm{fp}}}(L)$ & at most $DG_N$ nonzeros & $1+s_{\mathrm{fp}}+\lceil\log_2(L+1)\rceil$ value bits \\
First-layer grid biases $\boldsymbol{b}^{(1)}$ & $\{0,\pm1,\dots,\pm N\}$ & $\le 4DG_N$ & $\lceil\log_2(2N+1)\rceil$ code bits \\
HK penultimate unit biases $\boldsymbol{b}^{(\Delta-1)}$ & $+1$ & $G_N$ & fixed constant \\
Scaling entries $c$ & $nN$ & $D$ & $\lceil\log_2(nN+1)\rceil$ value bits \\
Routing / gating parameters & $\{0,2A\}$, $\{0,1\}$, biases $\{-A\}$ & $3D+d$ & $\mathcal{O}(1)$ code bits;\newline $\mathcal{O}(\log(1+L))$ value bits \\
\bottomrule
\end{tabular}
\par\smallskip
\parbox{0.92\linewidth}{\footnotesize \textsuperscript{*} The unquantized and quantized rows are alternative realizations of the only target-dependent parameter family. All other parameters depend solely on $(D,n,N,L)$.}
\end{center}

\begin{itemize}
    \item \emph{Remaining structural blocks:} the embedding $\F_{EB}$, gathering attention $\F_{SA}$, carried positional-code blocks $\I_n$, and diagonalization block $\F_{\mathrm{diag}}$ use weights in $\{0,1\}$ (and diagonalization biases in $\{0,-1\}$) determined solely by $(D,n,N,L)$.
    \item \emph{Codebook vs.\ uniform accounting:} the layerwise code-bit counts in the table describe optional finite-codebook encodings; under the common fixed-point format of Section~\ref{sec:dyadic-quant}, every stored scalar uses the same bit-width $w$, yielding $\operatorname{Bits}_{\mathrm{val}} = M_{\mathrm{nz}} w$ with $M_{\mathrm{nz}}=M_{EB}+M_{SA}+M_{FF}$.
    \item \emph{Expanded-matrix counting and value sharing:} nonzero counts above follow a conservative expanded-matrix convention; storing shared scalars $c=nN$ and $A=\lceil L\rceil$ once in an implementation does not change $M_{\mathrm{nz}}$ or $\operatorname{Bits}_{\mathrm{val}}$ as defined here.
\end{itemize}
\end{proposition}

\subsection{Uniform and H\"older Bounds under Coefficient Perturbations}\label{app:regularity-proof}

We use the $\ell^1$-H\"older seminorm $[g]_{\lambda,1}$ defined in Section~\ref{sec:preliminaries}, distinct from the Euclidean convention in~\eqref{eq:holder}. Lemma~\ref{lem:regularity-quantization} quantifies the seminorm perturbation under direct fixed-point truncation and the preserved regularity bound under coefficient contraction before quantization.

\begin{proof}[Proof of Lemma~\ref{lem:regularity-quantization}]
\textbf{Step~1: Amplitude bound.}
Since the Kuhn hat functions $\{h_{k,N}\}_{k=1}^{G_N}$ are nonnegative and form a partition of unity on $[0,1]^D$ ($\sum_{k=1}^{G_N} h_{k,N}(\boldsymbol{x}) = 1$), for every $\boldsymbol{x} \in [0,1]^D$ we have
\[
|\mathcal E_N(\boldsymbol x)| = \left| \sum_{k=1}^{G_N} e_k h_{k,N}(\boldsymbol x) \right|
\le \sum_{k=1}^{G_N} |e_k| h_{k,N}(\boldsymbol x) \le \delta \sum_{k=1}^{G_N} h_{k,N}(\boldsymbol x) = \delta,
\]
which proves $\|\mathcal E_N\|_\infty \le \delta$.

\noindent\textbf{Step~2: Gradient bound on each Kuhn simplex.}
To control the regularity, we first bound the gradient of $\mathcal E_N$ on each simplex of the Kuhn triangulation.
Consider an elementary grid cube $Q_{\boldsymbol u} = \prod_{i=1}^D [u_i/N, (u_i+1)/N]$ with multi-index $\boldsymbol u = (u_1,\ldots,u_D) \in \{0,\ldots,N-1\}^D$. Following the parity-reflected convention of \citet[Lemma~7.5 and Lemma~7.8]{hong2024bridging}, the Kuhn triangulation incorporates coordinate reflections according to the parity of $u_i$. Define the reflection sign along coordinate $i$ by $s_i \coloneqq (-1)^{u_i} \in \{\pm 1\}$.
The starting base corner $\boldsymbol w_0 \in Q_{\boldsymbol u}$ of the simplex has coordinates
\[
(\boldsymbol w_0)_i \coloneqq \begin{cases}
\frac{u_i}{N}, & \text{if } u_i \text{ is even } (s_i = +1), \\[4pt]
\frac{u_i+1}{N}, & \text{if } u_i \text{ is odd } (s_i = -1).
\end{cases}
\]
When $u_i$ is even, the simplex steps forward along the positive coordinate direction. When $u_i$ is odd, the cube is reflected along coordinate $i$, so the simplex starts from the upper facet $(u_i+1)/N$ and steps backward.
For any permutation $\pi$ of $[D]$, the corresponding Kuhn simplex $S \subset Q_{\boldsymbol u}$ is the convex hull of $D+1$ grid vertices $\boldsymbol w_0, \boldsymbol w_1, \ldots, \boldsymbol w_D$, generated along the coordinate staircase:
\begin{equation}\label{eq:kuhn-simplex-spine}
\boldsymbol w_j = \boldsymbol w_{j-1} + \frac{s_{\pi(j)}}{N}\mathbf{u}_{\pi(j)}, \qquad j = 1,\ldots,D,
\end{equation}
where $\mathbf{u}_i \in \R^D$ denotes the $i$-th standard unit basis vector.
Because each hat function $h_{k,N}$ is affine on $S$, the restriction $\mathcal E_N|_S$ is affine with constant gradient $\boldsymbol g_S \coloneqq \nabla(\mathcal E_N|_S) \in \R^D$. Since $\mathcal E_N$ interpolates the perturbation values at all grid vertices, it satisfies $\mathcal E_N(\boldsymbol v_k) = e_k$. Letting $e(\boldsymbol w_j)$ denote the perturbation value at vertex $\boldsymbol w_j$, the difference along the $j$-th edge obeys
\[
e(\boldsymbol w_j) - e(\boldsymbol w_{j-1}) = \mathcal E_N(\boldsymbol w_j) - \mathcal E_N(\boldsymbol w_{j-1})
= \boldsymbol g_S^\top (\boldsymbol w_j - \boldsymbol w_{j-1})
= \frac{s_{\pi(j)}}{N} (\boldsymbol g_S)_{\pi(j)}.
\]
Since $s_{\pi(j)} \in \{\pm 1\}$, multiplying by $N s_{\pi(j)}$ gives the $\pi(j)$-th partial derivative:
\[
(\boldsymbol g_S)_{\pi(j)} = N s_{\pi(j)} \bigl( e(\boldsymbol w_j) - e(\boldsymbol w_{j-1}) \bigr).
\]
Because $\pi$ is a bijection of $[D]$, as $j$ ranges over $\{1,\ldots,D\}$, $\pi(j)$ visits each coordinate $i \in [D]$ exactly once. Setting $j = \pi^{-1}(i)$ and using $|e(\boldsymbol w)| \le \delta$, every coordinate satisfies
\[
|(\boldsymbol g_S)_i| \le N \bigl( |e(\boldsymbol w_j)| + |e(\boldsymbol w_{j-1})| \bigr) \le 2N\delta.
\]
Taking the maximum over $i \in [D]$ yields $\|\boldsymbol g_S\|_\infty \le 2N\delta$.

\noindent\textbf{Step~3: Global Lipschitz bound and $\ell^1$-H\"older seminorm.}
Fix arbitrary $\boldsymbol x, \boldsymbol y \in [0,1]^D$ and consider the line segment $\gamma(t) \coloneqq (1-t)\boldsymbol x + t\boldsymbol y$ for $t \in [0,1]$.
Since $[0,1]^D$ is partitioned into finitely many closed convex simplices, the pre-images $\gamma^{-1}(S)$ induce a finite partition $0 = t_0 < t_1 < \cdots < t_m = 1$ such that on each subinterval $[t_{r-1}, t_r]$, the segment $\gamma(t)$ lies in a single simplex $S_r$.
On $(t_{r-1}, t_r)$, the composite function $\mathcal E_N \circ \gamma$ is differentiable with
\[
(\mathcal E_N \circ \gamma)'(t) = \boldsymbol g_{S_r}^\top (\boldsymbol y - \boldsymbol x).
\]
By H\"older's inequality,
\[
|(\mathcal E_N \circ \gamma)'(t)| \le \|\boldsymbol g_{S_r}\|_\infty \|\boldsymbol y - \boldsymbol x\|_1 \le 2N\delta \|\boldsymbol y - \boldsymbol x\|_1.
\]
Integrating over $t \in [0,1]$ yields the global $\ell^1$-Lipschitz bound:
\[
|\mathcal E_N(\boldsymbol y) - \mathcal E_N(\boldsymbol x)| \le 2N\delta \|\boldsymbol y - \boldsymbol x\|_1.
\]
Combining this Lipschitz bound with the amplitude bound $|\mathcal E_N(\boldsymbol y) - \mathcal E_N(\boldsymbol x)| \le 2\|\mathcal E_N\|_\infty \le 2\delta$, we obtain
\[
|\mathcal E_N(\boldsymbol y) - \mathcal E_N(\boldsymbol x)|
\le 2\delta \min\bigl\{ 1, \, N\|\boldsymbol y - \boldsymbol x\|_1 \bigr\}.
\]
Using the elementary inequality $\min\{1, t\} \le t^\lambda$ valid for all $t \ge 0$ and $\lambda \in (0,1]$, setting $t = N\|\boldsymbol y - \boldsymbol x\|_1$ gives
\[
|\mathcal E_N(\boldsymbol y) - \mathcal E_N(\boldsymbol x)| \le 2\delta N^\lambda \|\boldsymbol y - \boldsymbol x\|_1^\lambda.
\]
Dividing by $\|\boldsymbol y - \boldsymbol x\|_1^\lambda$ and taking the supremum over $\boldsymbol x \ne \boldsymbol y$ proves $[\mathcal E_N]_{\lambda,1} \le 2\delta N^\lambda$, establishing~\eqref{eq:kuhn-perturbation}.

\noindent\textbf{Step~4: Preserved regularity under coefficient contraction.}
For a target $f$ with $\|f\|_{C^{0,\lambda}} \le L$, we have $\|f\|_\infty \le L$ and $[f]_{\lambda,1} \le L$ (since $\|\boldsymbol x - \boldsymbol y\|_2 \le \|\boldsymbol x - \boldsymbol y\|_1$).
By Theorem~\ref{thm:hk} \citep[Theorem~4.1]{hong2024bridging}, the unquantized interpolant $\Phi \coloneqq \sum_{k=1}^{G_N} a_k h_{k,N}$ with $a_k = f(\boldsymbol v_k)$ satisfies $\|\Phi\|_\infty \le L$, $[\Phi]_{\lambda,1} \le L$, and $\|\Phi - f\|_\infty \le \eta$.
For perturbed coefficients $q_k$ satisfying $|q_k| \le L$ and $|q_k - (1-\rho)a_k| \le \delta$, define the quantized interpolant
\[
\Phi^q \coloneqq \sum_{k=1}^{G_N} q_k h_{k,N}.
\]
Because $|q_k| \le L$ and the Kuhn hat functions form a partition of unity, we immediately have $\|\Phi^q\|_\infty \le \max_k |q_k| \le L$.
Decomposing $q_k = (1-\rho)a_k + e_k$ with $|e_k| \le \delta$, we express $\Phi^q$ and its target error as
\[
\Phi^q = (1-\rho)\Phi + \mathcal E_N, \qquad \Phi^q - f = (\Phi - f) - \rho \Phi + \mathcal E_N.
\]
By the triangle inequality for $\|\cdot\|_\infty$,
\[
\|\Phi^q - f\|_\infty \le \|\Phi - f\|_\infty + \rho \|\Phi\|_\infty + \|\mathcal E_N\|_\infty
\le \underbrace{\eta}_{\text{interpolation error}} + \underbrace{\rho L}_{\text{contraction cost}} + \underbrace{\delta}_{\text{coefficient perturbation}},
\]
which proves~\eqref{eq:regularity-quant-error}.
Similarly, by the triangle inequality for the seminorm $[\cdot]_{\lambda,1}$ and the bound $[\mathcal E_N]_{\lambda,1} \le 2\delta N^\lambda$ from Step~3,
\[
[\Phi^q]_{\lambda,1} \le (1-\rho)[\Phi]_{\lambda,1} + [\mathcal E_N]_{\lambda,1}
\le \underbrace{(1-\rho)L}_{\text{contracted seminorm}} + \underbrace{2\delta N^\lambda}_{\text{seminorm perturbation}},
\]
which proves~\eqref{eq:regularity-quant-envelope}. In particular, when $2\delta N^\lambda \le \rho L$, the perturbation $2\delta N^\lambda$ is absorbed by the contraction margin $\rho L$, guaranteeing $[\Phi^q]_{\lambda,1} \le L$.
\end{proof}

\subsection{Finite-Precision Approximation}\label{app:finite-precision}

Recall the deterministic quantizer $\mathsf Q_{s_{\mathrm{fp}}}$ defined in~\eqref{eq:dyadic-quantizer}, which truncates its input toward zero using $s_{\mathrm{fp}}$ fractional bits.
The floor identity $0\le u-\lfloor u\rfloor<1$ for $u\ge0$ ensures that for every real scalar $z$,
\begin{equation}\label{eq:dyadic-quantizer-properties}
\mathsf Q_{s_{\mathrm{fp}}}(z)\in2^{-s_{\mathrm{fp}}}\mathbb Z,\qquad
|\mathsf Q_{s_{\mathrm{fp}}}(z)-z|<2^{-s_{\mathrm{fp}}},\qquad
|\mathsf Q_{s_{\mathrm{fp}}}(z)|\le|z|.
\end{equation}
The common fixed-point format and parameter bit complexity follow Section~\ref{sec:dyadic-quant}.

\begin{proof}[Proof of Theorem~\ref{thm:finite-precision-main}]
The result combines the continuous approximation of Theorem~\ref{thm:main} with the perturbation bound of Lemma~\ref{lem:regularity-quantization} and the parameter characterization of Proposition~\ref{prop:bit-share}.

\noindent\textbf{1. Approximation and regularity.}
Applying Theorem~\ref{thm:main} with tolerance $\eta=\varepsilon/2$, for each component $r=(p-1)n+q$ we obtain an unquantized interpolant $\Phi_r$ with $\|\Phi_r-f_r\|_\infty\le\eta$, $[\Phi_r]_{\lambda,1}\le L$, and $\|\Phi_r\|_\infty\le L$.
Quantizing the output coefficients gives errors $|Q^{\mathrm{fp}}_{rk} - f_r(\boldsymbol v_k)| < 2^{-s_{\mathrm{fp}}}$ with $|Q^{\mathrm{fp}}_{rk}|\le L$.
Because the Kuhn hat functions form a nonnegative partition of unity, every pre-gating component satisfies $|\sum_k Q^{\mathrm{fp}}_{rk} h_{k,N}(\boldsymbol x)| \le L \le A$, so the position gate~\eqref{eq:gated-output} and Lemma~\ref{lem:fnn-to-transformer} remain exact without an output-clipping head, giving $\|(\T_\varepsilon^{\mathrm{fp}})_{pq}\|_{L^\infty}\le L$.

Setting $\rho = 0$ and $\delta = 2^{-s_{\mathrm{fp}}}$ in Lemma~\ref{lem:regularity-quantization} then yields
\[
\|(\T_\varepsilon^{\mathrm{fp}})_{pq}-f_{pq}\|_{L^\infty}
\le \eta + 2^{-s_{\mathrm{fp}}} \le \varepsilon,
\qquad
[(\T_\varepsilon^{\mathrm{fp}})_{pq}]_{\lambda,1}
\le L + 2^{1-s_{\mathrm{fp}}}N^\lambda = L + \tau_\varepsilon.
\]

By~\eqref{eq:direct-fp-schedule}, $\varepsilon/2 < 2^{1-s_{\mathrm{fp}}} \le \varepsilon$ and $(D/2)^\lambda(2L/\varepsilon) \le N^\lambda < (D/2)^\lambda(2L/\varepsilon) + 1$ (using $(a+b)^\lambda \le a^\lambda + b^\lambda$ for $a,b\ge 0$ and $\lambda\in(0,1]$). Multiplying these inequalities gives
\[
\left(\frac{D}{2}\right)^\lambda L < \tau_\varepsilon < 2\left(\frac{D}{2}\right)^\lambda L + \varepsilon < 2\left(\frac{D}{2}\right)^\lambda L + 1
\]
for all $\varepsilon\in(0,1)$, so $\tau_\varepsilon = \Theta(1)$ for fixed $(D,L,\lambda)$.

\noindent\textbf{2. Common fixed-point representation.}
Proposition~\ref{prop:bit-share} categorizes every parameter family in $\T_\varepsilon$:
hidden weights belong to $\{0,\pm1,\pm1/2\}$, while grid biases, scaling entries, and routing matrices are integers bounded by $B_\varepsilon$.
Because $s_{\mathrm{fp}}\ge1$, half-integers and integers are all multiples of $2^{-s_{\mathrm{fp}}}$.
The quantized output coefficients $Q^{\mathrm{fp}}$ also belong to $2^{-s_{\mathrm{fp}}}\mathbb Z\cap[-L,L]$ by~\eqref{eq:dyadic-quantizer-properties}.
All stored network parameters therefore belong to $2^{-s_{\mathrm{fp}}}\mathbb Z\cap[-B_\varepsilon,B_\varepsilon]$.

\noindent\textbf{3. Complexity orders.}
Quantization preserves the allowed parameter positions and cannot increase the number of nonzero parameters, so the nonzero-count bound in Theorem~\ref{thm:main} gives $M_{\mathrm{nz}}(\T_\varepsilon^{\mathrm{fp}}) = \mathcal O(\varepsilon^{-D/\lambda})$.
For fixed $(d,n,L,\lambda)$ as $\varepsilon\downarrow 0$, we have $N = \Theta(\varepsilon^{-1/\lambda})$, $B_\varepsilon = \mathcal O(N)$, and $s_{\mathrm{fp}} = \log_2(1/\varepsilon) + \mathcal O(1)$.
The parameter bit-width and stored-value bit complexity from Section~\ref{sec:dyadic-quant} are:
\begin{align*}
w_\varepsilon &= 1 + s_{\mathrm{fp}} + \lceil\log_2(B_\varepsilon+1)\rceil = \mathcal O(\log(1/\varepsilon)), \\
\operatorname{Bits}_{\mathrm{val}}(\T_\varepsilon^{\mathrm{fp}}) &= M_{\mathrm{nz}}(\T_\varepsilon^{\mathrm{fp}})w_\varepsilon = \mathcal O(\varepsilon^{-D/\lambda}\log(1/\varepsilon)). \qedhere
\end{align*}
\end{proof}

\begin{proof}[Proof of Corollary~\ref{cor:regularity-quantization}]
The contraction schedule sets $\eta = \min\{\varepsilon, L\}/3$, $\rho = \eta/L \le 1/3$, and chooses $s_{\mathrm{fp}}$ such that
\[
\delta = 2^{-s_{\mathrm{fp}}}\le\frac{\eta}{2N^\lambda},
\qquad\text{whence}\qquad
2\delta N^\lambda = 2^{1-s_{\mathrm{fp}}}N^\lambda\le\eta=\rho L.
\]
Let $Q^{(\rho,\mathrm{fp})}_{rk} = \mathsf Q_{s_{\mathrm{fp}}}((1-\rho)f_r(\boldsymbol v_k))$.
Then $|Q^{(\rho,\mathrm{fp})}_{rk} - (1-\rho)f_r(\boldsymbol v_k)| < \delta$ and $|Q^{(\rho,\mathrm{fp})}_{rk}|\le (1-\rho)L$.
Applying Lemma~\ref{lem:regularity-quantization} with contraction parameter $\rho$ and error $\delta = 2^{-s_{\mathrm{fp}}}$ gives:
\begin{align*}
[(\T_\varepsilon^{(\rho,\mathrm{fp})})_{pq}]_{\lambda,1}
&\le (1-\rho)L + 2\delta N^\lambda \le (1-\rho)L + \rho L = L, \\
\|(\T_\varepsilon^{(\rho,\mathrm{fp})})_{pq}-f_{pq}\|_{L^\infty}
&\le \eta + \rho L + \delta \le \eta + \eta + \frac{\eta}{2} = \frac{5}{2}\eta \le \frac{5}{6}\varepsilon.
\end{align*}
Since $|Q^{(\rho,\mathrm{fp})}_{rk}|\le (1-\rho)L$, the position gate~\eqref{eq:gated-output} remains exact and $\|(\T_\varepsilon^{(\rho,\mathrm{fp})})_{pq}\|_{L^\infty}\le(1-\rho)L$.

For the complexity orders, $2N^\lambda/\eta = \Theta(\varepsilon^{-2})$ gives $s_{\mathrm{fp}} = 2\log_2(1/\varepsilon) + \mathcal O(1)$.
Because $|Q^{(\rho,\mathrm{fp})}_{rk}| \le L$, the magnitude bound remains $B_\varepsilon = \mathcal O(N)$, while the nonzero count retains the asymptotic upper-bound order $M_{\mathrm{nz}}(\T_\varepsilon^{(\rho,\mathrm{fp})}) = \mathcal O(\varepsilon^{-D/\lambda})$ as in Theorem~\ref{thm:finite-precision-main}.
The storage upper-bound orders $w_\varepsilon = \mathcal O(\log(1/\varepsilon))$ and $\operatorname{Bits}_{\mathrm{val}}(\T_\varepsilon^{(\rho,\mathrm{fp})}) = \mathcal O(\varepsilon^{-D/\lambda}\log(1/\varepsilon))$ are preserved.
\end{proof}

\paragraph{Details for Remark~\ref{rem:storage-lower} (storage lower bound).}
Let $M(\varepsilon)$ be the $L^\infty$ packing number of $\mathcal B_L$ with pairwise distances strictly greater than $\varepsilon$ \citep[Definition~2.5]{ou2024regimes}. For fixed $(D,L,\lambda)$, \citet{kolmogorov1959entropy} give $\log_2 M(2\varepsilon)\ge c\,\varepsilon^{-D/\lambda}$ for constants $c,\varepsilon_0>0$ and all $\varepsilon\in(0,\varepsilon_0]$, yielding the $\Omega(\varepsilon^{-D/\lambda})$ worst-case bit lower bound \citep[Proposition~2.2 and Lemma~2.7]{ou2024regimes} (see also \citealp[Propositions~1--2]{mao2026bitcomplexity}). For any fixed architecture with $P$ target-dependent parameters encoded using $\mathcal O(\log(1/\varepsilon))$ bits each, this implies $P=\Omega(\varepsilon^{-D/\lambda}/\log(1/\varepsilon))$. The matrix-valued class inherits both bounds by allowing only $f_{11}$ to be nonzero.

\section{The Statistical Class and Its Approximation Bound}\label{app:statistical-details}

\subsection{Setup}\label{app:stat-setup}

We adopt the nonparametric regression model~\eqref{eq:regression-model} and conditional sub-Gaussian noise assumption~\eqref{eq:noise-cond} from Section~\ref{sec:generalization}. For $r=(p-1)n+q$, let $f_{0,r}:[0,1]^D\to\R$ denote the flattened scalar component of $(f_0)_{pq}$.
For any measurable matrix-valued function $g:[0,1]^{d\times n}\to\R^{d\times n}$, we denote its empirical norm and empirical inner product by
\begin{equation*}
\norm{g}_m^2\coloneqq\frac{1}{m}\sum_{i=1}^m\norm{g(\X_i)}_F^2,
\qquad
\langle g,h\rangle_m\coloneqq \frac{1}{m}\sum_{i=1}^m\langle g(\X_i),h(\X_i)\rangle_F.
\end{equation*}
For a sample-dependent predictor such as an empirical risk minimizer $\hat\T_m$, the population norm $\|\hat\T_m - \boldsymbol{f}_0\|_{L^2(P_{\X})}^2 = \mathbb{E}_{\X}[\|\hat\T_m(\X) - \boldsymbol{f}_0(\X)\|_F^2]$ integrates over a fresh test point $\X\sim P_{\X}$ independent of the training data, while the outer expectation in risk bounds averages over the training pairs $(\X_i,\Y_i)_{i=1}^m$. As in the main text, asymptotic constants may depend on $(D,L,\lambda,\sigma^2)$ but not on $m$.

\begin{theorem}[Finite-Class ERM Oracle Inequality]\label{thm:finite-class-oracle}
In the regression setup above, let $\mathcal{F}$ be any data-independent finite class of measurable matrix-valued predictors satisfying $\|\T(\X)\|_F\le\sqrt D A$ for every $\T\in\mathcal{F}$ and every $\X$, with $A=\lceil L\rceil$. If some $\T^*\in\mathcal{F}$ satisfies $\|\T^*-\boldsymbol f_0\|_{L^\infty,\ell^\infty}\le a$, then every measurable exact ERM over $\mathcal{F}$ satisfies
\[
\mathbb E\norm{\hat\T_m-\boldsymbol f_0}_{L^2(P_{\X})}^2
\le 50Da^2+(128\sigma^2+240DA^2)
\frac{\log(3|\mathcal F|)+1}{m}.
\]
The numerical constants are explicit but not optimized. A fixed ordering of $\mathcal F$ provides measurable
tie-breaking for an exact ERM. Appendix~\ref{app:erm-proof} proves the bound.
\end{theorem}

\subsection{MLP Output-Coefficient Truncation and Stability}\label{sec:quantized-class}

For any $N\in\N_+$, let $G_N=(N+1)^D$. For $s\in\N_+$, let $\T_{N,Q}$ denote the constructive Transformer obtained from Lemma~\ref{lem:fnn-to-transformer} at resolution $N$, with output-coefficient matrix replaced by $Q\in\mathcal D_s(L)^{D\times G_N}$ and all other parameters held fixed.

\begin{lemma}[Stability of the Kuhn-Hat Expansion]\label{lem:output-stability}
For the final-domain Kuhn hat functions $\{h_{k,N}\}_{k=1}^{G_N}$ (nonnegative, and summing to one pointwise) and any coefficient vectors $\boldsymbol\alpha,\boldsymbol\beta\in\R^{G_N}$,
\begin{equation*}
\norm{\sum_{k=1}^{G_N}(\alpha_k-\beta_k)h_{k,N}}_{L^\infty}\le\norm{\boldsymbol\alpha-\boldsymbol\beta}_{\ell^\infty},
\qquad
\norm{\sum_{k=1}^{G_N}\alpha_kh_{k,N}}_{L^\infty}\le\norm{\boldsymbol\alpha}_{\ell^\infty}.
\end{equation*}
\end{lemma}

\begin{proof}
By the partition of unity ($h_{k,N}\ge0$, $\sum_k h_{k,N}=1$), $\bigl|\sum_k (\alpha_k-\beta_k)h_{k,N}(\boldsymbol x)\bigr|\le\sum_k |\alpha_k-\beta_k|h_{k,N}(\boldsymbol x)\le\max_k|\alpha_k-\beta_k|$, and likewise $\bigl|\sum_k \alpha_k h_{k,N}(\boldsymbol x)\bigr|\le\max_k|\alpha_k|$.
\end{proof}

\begin{lemma}[Quantization Stability]\label{lem:quant-stability}
Under the H\"older assumptions of Theorem~\ref{thm:main}, fix any $N\in\N_+$ and let $\T$ be the constructive Transformer at that resolution. For $s\in\N_+$, let $Q^\star \in \mathcal{D}_s(L)^{D\times G_N}$ have entries $Q^\star_{rk} = \mathsf Q_s(\W^{(\Delta)}_{rk})$ obtained by truncation toward zero of the MLP output-coefficient matrix $\W^{(\Delta)}$, with resulting Transformer $\T_{N,Q^\star}$.
\begin{enumerate}[label=(\roman*)]
\item For every $s\in\N_+$, the output truncation error satisfies
\begin{equation}\label{eq:quant-raw-bound}
\|\T - \T_{N,Q^\star}\|_{L^\infty,\ell^\infty} < 2^{-s}.
\end{equation}
\item If additionally $\varepsilon\in(0,1)$, $N\ge \lceil\frac{D}{2}(L/\varepsilon)^{1/\lambda}\rceil$, and $s\ge \lceil\log_2(1/\varepsilon)\rceil$, then
\begin{equation*}
\|\T - \T_{N,Q^\star}\|_{L^\infty,\ell^\infty} \le \varepsilon,
\qquad
\|\T_{N,Q^\star}-\boldsymbol{f}\|_{L^\infty,\ell^\infty}\le 2\varepsilon.
\end{equation*}
\end{enumerate}
\end{lemma}

\begin{proof}
By Proposition~\ref{prop:bit-share}, truncation changes only the MLP output-coefficient matrix, whose entries satisfy $|\W^{(\Delta)}_{rk}|\le L$ by Proposition~\ref{prop:hk-params}(iv). The quantizer $\mathsf Q_s$ satisfies $|\mathsf Q_s(z)-z| < 2^{-s}$ and $|\mathsf Q_s(z)|\le |z|\le L$ for all $|z|\le L$, so $Q^\star \in \mathcal D_s(L)^{D\times G_N}$ with $|Q^\star_{rk}|\le L\le A$ ($A=\lceil L\rceil$).
Applying Lemma~\ref{lem:output-stability} rowwise, the partition of unity gives, for every $Q\in\mathcal{D}_s(L)^{D\times G_N}$ and every $r\in[D]$,
\begin{equation*}
\bigl|(Q\boldsymbol h_N(\boldsymbol{x}))_r\bigr|
\le\sum_{k=1}^{G_N}|Q_{rk}|h_{k,N}(\boldsymbol{x})
\le L \le A.
\end{equation*}
Hence the position-gating identity~\eqref{eq:gated-output} remains exact: the terminal redistribution affine layer returns the corresponding component of $Q\boldsymbol h_N(\boldsymbol{x})$. Applying Lemma~\ref{lem:output-stability} to each row of $Q^\star-\W^{(\Delta)}$ gives
\[
\|\T-\T_{N,Q^\star}\|_{L^\infty,\ell^\infty}
=\|(\W^{(\Delta)}-Q^\star)\boldsymbol h_N\|_{L^\infty,\ell^\infty}
< 2^{-s},
\]
which proves~(i) for every $N\in\N_+$. For~(ii), $s\ge \lceil\log_2(1/\varepsilon)\rceil$ implies $2^{-s}\le\varepsilon$, ensuring $\|\T-\T_{N,Q^\star}\|_{L^\infty,\ell^\infty}\le\varepsilon$. By Theorem~\ref{thm:hk}, the grid condition gives $\|\T-\boldsymbol{f}\|_{L^\infty,\ell^\infty}\le L(D/(2N))^\lambda\le\varepsilon$. The triangle inequality yields $\|\T_{N,Q^\star}-\boldsymbol{f}\|_{L^\infty,\ell^\infty}\le 2\varepsilon$.
\end{proof}

\subsection{A Finite Structured Transformer Class for Nonparametric Regression}\label{sec:variable-hidden}

At resolution $N \in \N_+$ and fractional-bit count $s \in \N_+$, the architecture is that of Theorem~\ref{thm:main} equipped with a fixed componentwise output-clipping head. To establish the regression rate, we define a structured finite-precision Transformer class whose internal parameters vary over discrete grids.

\paragraph{Layerwise parameter classes.}
We allow three parameter families to enter the data-independent discrete class:
\begin{itemize}
    \item \emph{Active hidden weights:} on the active index set $\mathcal M_N$ of nonzero positions in $\W^{(1)},\ldots,\W^{(\Delta-1)}$ ($|\mathcal{M}_N| = \mathcal{O}(DG_N)$, Proposition~\ref{prop:hk-params}), first-layer weights lie in $\{0,\pm1\}$ and internal-layer weights lie in $\{0,\pm\tfrac12\}$ (Proposition~\ref{prop:hk-params}(iii)--(iv)), while all entries outside $\mathcal{M}_N$ remain zero.
    \item \emph{First-layer grid biases:} from the layer-by-layer architecture in Appendix~\ref{sec:external} (Table~\ref{tab:hk-layer-blueprint}), the first hidden layer width is at most $2DG_N$ when $D\ge 2$ and equals $4G_N = 4DG_N$ when $D=1$. Thus the fixed set of first-layer bias slots satisfies $M_{\mathrm{bias},N} \le 4DG_N = \mathcal{O}(DG_N)$, with each slot taking values in $\{-N,-N+1,\dots,N\}$.
    \item \emph{Output coefficients:} the embedded coefficient matrix $Q$ varies in $\mathcal{D}_s(L)^{D\times G_N}$, with $\mathcal{D}_s(L) = 2^{-s}\mathbb{Z}\cap[-L,L]$.
\end{itemize}
All remaining structural components (the input-scaling scalar $nN$, positional-gating constants $2A$ and $-A$, attention matrices $\W_Q=\W_K=\zero$, $\W_V$ and $\W_O$, positional-code-carry blocks, routing and redistribution entries, penultimate unit biases $+1$, and inactive coordinates) remain fixed to their constructive values. We collect the allowable internal configurations (the first two families above) into a finite set $\mathcal{P}_{N,s}$, which contains the constructive choice $\vartheta_N^\star$ from Proposition~\ref{prop:bit-share} for every $s\ge1$.

\paragraph{Final clipping and class definition.}
Let $\T_{\vartheta,Q}$ denote the Transformer realized by internal configuration $\vartheta\in\mathcal{P}_{N,s}$ and output matrix $Q\in\mathcal{D}_s(L)^{D\times G_N}$. For a scalar $z$, define the componentwise clipping map $\Pi_A(z) \coloneqq \min\{A, \max\{-A, z\}\}$ with $A = \lceil L\rceil$. For every coordinate $y=(f_0)_{pq}(\X)\in[-A,A]$, metric projection onto $[-A,A]$ gives $|\Pi_A(z)-y|\le |z-y|$. Applied componentwise, this also yields $\|\Pi_A(\T(\X))\|_F\le\sqrt D A$ for every network output. The clipping map admits the two-affine-stage ReLU realization
\begin{equation*}
\Pi_A(z) = -A + \sigma_R(z+A) - \sigma_R(z-A),
\end{equation*}
which has hidden width $2D$ and at most $7D$ fixed entries when flattened (or width $2d$ and at most $7d$ entries columnwise). Merged with the terminal redistribution layer, it adds a single affine stage. Because its parameters depend only on $L$ through $A$, clipping adds no class multiplicity. The class is
\begin{equation*}
\mathcal{T}_{N,s} \coloneqq \bigl\{\Pi_A \circ \T_{\vartheta,Q} : \vartheta \in \mathcal{P}_{N,s},\; Q \in \mathcal{D}_s(L)^{D\times G_N}\bigr\}.
\end{equation*}

\begin{proof}[Proof of Theorem~\ref{thm:variable-hidden}]
First, the class $\mathcal{T}_{N,s}$ is finite and data-independent. Its cardinality is bounded by the product of the layerwise codebook sizes:
\begin{equation*}
|\mathcal{T}_{N,s}| \le 3^{|\mathcal{M}_N|} (2N+1)^{M_{\mathrm{bias},N}} |\mathcal{D}_s(L)|^{DG_N}.
\end{equation*}
Using $|\mathcal{D}_s(R)| = 2\lfloor 2^s R\rfloor + 1 \le 2^{s+1}(R+1)$, the log-cardinality satisfies
\begin{align*}
\log|\mathcal{T}_{N,s}|
&\le |\mathcal{M}_N|\log 3 + M_{\mathrm{bias},N}\log(2N+1)
+ DG_N\bigl[(s+1)\log 2 + \log(L+1)\bigr].
\end{align*}
Since $|\mathcal{M}_N|=\mathcal{O}(DG_N)$ and $M_{\mathrm{bias},N}=\mathcal{O}(DG_N)$, we have
\begin{equation*}
\log|\mathcal{T}_{N,s}| = \mathcal{O}\bigl(DG_N(1 + \log N + s + \log(1+L))\bigr).
\end{equation*}
At $N=N_m$ and $s=s_m$, because $\log N_m = \mathcal{O}(\log m)$ and $s_m = \mathcal{O}(\log m)$, this yields
\begin{equation}\label{eq:class-cardinality-bound}
\log|\mathcal{T}_{N_m,s_m}| = \mathcal{O}(DG_{N_m}\log m).
\end{equation}

Define $\T^\star \coloneqq \Pi_A \circ \T_{\vartheta_{N_m}^\star, Q_m^\star} \in \mathcal{T}_{N_m,s_m}$ by selecting the exact constructive internal configuration $\vartheta_{N_m}^\star \in \mathcal{P}_{N_m,s_m}$ from Proposition~\ref{prop:bit-share} and truncating only the nodal values via $Q_{m,rk}^\star = \mathsf Q_{s_m}(f_{0,r}(\boldsymbol v_k)) \in \mathcal{D}_{s_m}(L)$. By Theorem~\ref{thm:hk}, applied componentwise through the exact identity of Lemma~\ref{lem:fnn-to-transformer}, the unquantized constructive Transformer $\T$ at resolution $N_m$ satisfies $\|\T - \boldsymbol{f}_0\|_{L^\infty,\ell^\infty} \le L(D/(2N_m))^\lambda$. By Lemma~\ref{lem:quant-stability}(i), replacing the unquantized output coefficients $\W^{(\Delta)}$ with $Q_m^\star = \mathsf Q_{s_m}(\W^{(\Delta)})$ incurs uniform error strictly bounded by $2^{-s_m}$. Since $\boldsymbol f_0(\X)\in[-A,A]^{d\times n}$, componentwise projection onto this box cannot increase the Frobenius or componentwise $\ell^\infty$ distance, so
\begin{equation*}
\|\Pi_A(\T_{\vartheta_{N_m}^\star,Q_m^\star}) - \boldsymbol{f}_0\|_{L^\infty,\ell^\infty}
\le \|\T_{\vartheta_{N_m}^\star,Q_m^\star} - \boldsymbol{f}_0\|_{L^\infty,\ell^\infty}
\le a_m,
\end{equation*}
where $a_m \coloneqq L(D/(2N_m))^\lambda + 2^{-s_m}$.
Clipping ensures $\|\Pi_A(\T_{\vartheta,Q})(\X)\|_F \le \sqrt{D}A$ for every $\vartheta, Q, \X$. Applying Theorem~\ref{thm:finite-class-oracle} to $\mathcal{F}=\mathcal{T}_{N_m,s_m}$ with $\T^\star$ as the comparison element yields
\begin{equation*}
\mathbb{E}\norm{\hat\T_m - \boldsymbol{f}_0}_{L^2(P_{\X})}^2
\le 50Da_m^2+(128\sigma^2+240DA^2)
\frac{\log(3|\mathcal{T}_{N_m,s_m}|)+1}{m}.
\end{equation*}
We now evaluate the bias and variance terms. With $N_m = \lceil \frac{D}{2}(m/\log(em))^{\frac{1}{2\lambda+D}}\rceil$ and $s_m = \lceil \frac{\lambda}{2\lambda+D}\log_2 m\rceil$, the squared approximation bias satisfies
\begin{equation*}
D a_m^2 = \mathcal{O}\!\left(N_m^{-2\lambda} + 2^{-2s_m}\right) = \mathcal{O}\!\left(\left(\frac{\log(em)}{m}\right)^{\frac{2\lambda}{2\lambda+D}}\right).
\end{equation*}
For the variance terms, since $G_{N_m} = (N_m+1)^D = \mathcal{O}((m/\log(em))^{D/(2\lambda+D)})$, inserting~\eqref{eq:class-cardinality-bound} gives
\begin{equation*}
\frac{\log|\mathcal{T}_{N_m,s_m}|}{m} = \mathcal{O}\!\left(\frac{DG_{N_m}\log m}{m}\right) = \mathcal{O}\!\left(\left(\frac{\log(em)}{m}\right)^{\frac{2\lambda}{2\lambda+D}}\right).
\end{equation*}
Because $2\lambda/(2\lambda+D)<1$ and $m\ge2$, the remainder $m^{-1}$ is of strictly smaller order $\mathcal{O}(m^{-1}) = o((\log(em)/m)^{\frac{2\lambda}{2\lambda+D}})$. Combining these bounds yields~\eqref{eq:erm-risk-bound}.
\end{proof}

\subsection{Proof of Proposition~\ref{prop:constrained-erm}}\label{app:constrained-erm}

\begin{proof}
Use $N_m$, $s_m'$, and $c_{D,L,\lambda}$ as defined in the proposition, and set
\begin{equation*}
\eta_m\coloneqq L\Bigl(\frac{D}{2N_m}\Bigr)^\lambda,
\qquad
\rho_m\coloneqq\frac{\eta_m}{L}=\Bigl(\frac{D}{2N_m}\Bigr)^\lambda.
\end{equation*}

\noindent\textbf{Step 1: Parameters and nonemptiness.}
Since $m\ge2$, $\lambda\in(0,1]$, $D\ge1$, and $c_{D,L,\lambda}\ge0$, we have $\frac{2\lambda}{2\lambda+D}\log_2 m+c_{D,L,\lambda}>0$, so $s_m'\in\N_+$ and $s_m'=\mathcal O(\log m)$ for fixed $(D,L,\lambda)$. Moreover, $m/\log(em)\ge2/\log(2e)>1$, so $(m/\log(em))^{1/(2\lambda+D)}>1$ and
\begin{equation*}
\frac{D}{2}
< \frac{D}{2}\Bigl(\frac{m}{\log(em)}\Bigr)^{\frac{1}{2\lambda+D}}
\le N_m
< \frac{D}{2}\Bigl(\frac{m}{\log(em)}\Bigr)^{\frac{1}{2\lambda+D}}+1
< \frac{D+2}{2}\Bigl(\frac{m}{\log(em)}\Bigr)^{\frac{1}{2\lambda+D}}.
\end{equation*}
The lower bound implies $N_m>D/2$, so $0<\eta_m<L$ and $0<\rho_m<1$.

To verify directly that $\mathcal H_m$ is nonempty for every $m\ge2$, take the constructive internal configuration $\vartheta_{N_m}^\star\in\mathcal P_{N_m,s_m'}$ and the zero output matrix $Q=\zero\in\mathcal D_{s_m'}(L)^{D\times G_{N_m}}$. As shown in the proof of Lemma~\ref{lem:quant-stability}, the position-gating identity remains exact for every $Q\in\mathcal D_{s_m'}(L)^{D\times G_{N_m}}$, so Lemma~\ref{lem:fnn-to-transformer} gives $[\T_{\vartheta_{N_m}^\star,\zero}(\X)]_{pq}=0$ for all $\X\in[0,1]^{d\times n}$, $p\in[d]$, and $q\in[n]$. Since $\Pi_A(0)=0$, the zero predictor $\Pi_A\circ\T_{\vartheta_{N_m}^\star,\zero}\equiv\zero$ belongs to $\mathcal T_{N_m,s_m'}$ and satisfies $[(\zero)_{pq}]_{\lambda,1}=0\le L$ and $\|(\zero)_{pq}\|_{L^\infty}=0\le L$. Thus $\mathcal H_m$ is nonempty for all $m\ge2$.

\noindent\textbf{Step 2: Comparison element for every $m\ge2$.}
Using the upper bound on $N_m$ from Step~1 together with $\log(em)>1$ and $2^{c_{D,L,\lambda}}\ge\frac{2^{1-\lambda}(D+2)^{2\lambda}}{LD^\lambda}$, we obtain
\begin{equation*}
\frac{2N_m^\lambda}{\eta_m}
= \frac{2^{1+\lambda}N_m^{2\lambda}}{LD^\lambda}
< \frac{2^{1-\lambda}(D+2)^{2\lambda}}{LD^\lambda}\Bigl(\frac{m}{\log(em)}\Bigr)^{\frac{2\lambda}{2\lambda+D}}
\le 2^{c_{D,L,\lambda}} m^{\frac{2\lambda}{2\lambda+D}}
\le 2^{s_m'}.
\end{equation*}
Therefore, for every $m\ge2$,
\begin{equation*}
2\cdot2^{-s_m'}N_m^\lambda\le\eta_m=\rho_m L,
\qquad
2^{-s_m'}\le\frac{\eta_m}{2N_m^\lambda}\le\frac{\eta_m}{2}<\eta_m.
\end{equation*}
For $r\in[D]$ and $k\in[G_{N_m}]$, define $Q^{\rho_m}_{rk}\coloneqq\mathsf Q_{s_m'}\bigl((1-\rho_m)f_{0,r}(\boldsymbol v_k)\bigr)$. Since $|(1-\rho_m)f_{0,r}(\boldsymbol v_k)|\le L$ and truncation toward zero does not increase magnitudes, $Q^{\rho_m}\in\mathcal D_{s_m'}(L)^{D\times G_{N_m}}$ and $|Q^{\rho_m}_{rk}-(1-\rho_m)f_{0,r}(\boldsymbol v_k)|<2^{-s_m'}$. Let $\T^{\rho_m}\coloneqq\Pi_A\circ\T_{\vartheta_{N_m}^\star,Q^{\rho_m}}\in\mathcal T_{N_m,s_m'}$. By the exact position-gating identity from the proof of Lemma~\ref{lem:quant-stability} and Lemma~\ref{lem:fnn-to-transformer}, for $r=(p-1)n+q$,
\begin{equation*}
\bigl[\T_{\vartheta_{N_m}^\star,Q^{\rho_m}}(\X)\bigr]_{pq}=\Phi^{\rho_m}_r(\X^{\flt}),
\qquad
\Phi^{\rho_m}_r\coloneqq\sum_{k=1}^{G_{N_m}}Q^{\rho_m}_{rk}h_{k,N_m}.
\end{equation*}
By Theorem~\ref{thm:hk}, the unquantized interpolant $\Phi_r=\sum_k f_{0,r}(\boldsymbol v_k)h_{k,N_m}$ satisfies $\|\Phi_r-f_{0,r}\|_\infty\le L(D/(2N_m))^\lambda=\eta_m$. Since $\|f_{0,r}\|_{C^{0,\lambda}}\le L$, Lemma~\ref{lem:regularity-quantization} applies with $\delta=2^{-s_m'}$ and gives
\begin{align*}
\|\Phi^{\rho_m}_r\|_\infty&\le L,\\
\|\Phi^{\rho_m}_r-f_{0,r}\|_\infty&\le\eta_m+\rho_m L+2^{-s_m'}\le3\eta_m,\\
[\Phi^{\rho_m}_r]_{\lambda,1}&\le(1-\rho_m)L+2\cdot2^{-s_m'}N_m^\lambda\le L,
\end{align*}
where the last two inequalities use the precision bounds above. Because $\|\Phi^{\rho_m}_r\|_\infty\le L\le A$, the clipping $\Pi_A$ acts as the identity on these outputs, so $(\T^{\rho_m})_{pq}=\Phi^{\rho_m}_r\circ(\cdot)^{\flt}$. Row-major flattening maps the entrywise $\ell^1$ distance on $[0,1]^{d\times n}$ isometrically onto the $\ell^1$ distance on $[0,1]^D$. Therefore $\T^{\rho_m}\in\mathcal H_m$ and $\|\T^{\rho_m}-\boldsymbol f_0\|_{L^\infty,\ell^\infty}\le3\eta_m$ for every $m\ge2$.

\noindent\textbf{Step 3: Risk bound.}
Membership in $\mathcal H_m$ is determined by deterministic conditions on the functions in $\mathcal T_{N_m,s_m'}$, so $\mathcal H_m$ is a finite, data-independent class. Theorem~\ref{thm:finite-class-oracle} holds for every measurable exact empirical risk minimizer $\tilde\T_m\in\mathcal H_m$, and breaking ties by a fixed ordering of $\mathcal H_m$ gives one such measurable selection. Its elements satisfy $\|\T(\X)\|_F\le\sqrt DA$ because of the clipping head. Applying Theorem~\ref{thm:finite-class-oracle} to $\mathcal F=\mathcal H_m$ with comparison element $\T^{\rho_m}$ and $a=3\eta_m$ for any $m\ge2$ gives
\begin{equation*}
\mathbb E\norm{\tilde\T_m-\boldsymbol f_0}_{L^2(P_{\X})}^2
\le450D\eta_m^2+(128\sigma^2+240DA^2)\frac{\log(3|\mathcal H_m|)+1}{m}.
\end{equation*}
Since $\mathcal H_m\subseteq\mathcal T_{N_m,s_m'}$, the cardinality bound in the proof of Theorem~\ref{thm:variable-hidden} gives
\begin{align*}
\log|\mathcal H_m|&\le\log|\mathcal T_{N_m,s_m'}|\\
&=\mathcal O\bigl(DG_{N_m}(1+\log N_m+\log m+c_{D,L,\lambda}+\log(1+L))\bigr)\\
&=\mathcal O(DG_{N_m}\log m)
\end{align*}
for fixed $(D,L,\lambda)$, using $\log N_m=\mathcal O(\log m)$ and $s_m'=\mathcal O(\log m)$. This is the same order as~\eqref{eq:class-cardinality-bound}. Finally, $D\eta_m^2=\mathcal O(N_m^{-2\lambda})$. Both terms are therefore bounded as in the proof of Theorem~\ref{thm:variable-hidden}, which yields~\eqref{eq:erm-risk-bound} with $\hat\T_m$ replaced by $\tilde\T_m$ for all $m\ge2$ (for fixed $D,L,\lambda,\sigma^2$). The regularity statement holds because $\tilde\T_m\in\mathcal H_m$.
\end{proof}

\section{Proof of the Finite-Class ERM Oracle Inequality}\label{app:erm-proof}

\begin{lemma}[Bernstein's Inequality and Inversion]\label{lem:bernstein}
Let $\{Z_i\}_{i=1}^m$ be independent zero-mean real random variables satisfying $|Z_i|\le U$ almost surely and $\frac{1}{m}\sum_{i=1}^m\operatorname{Var}(Z_i)\le V$.
\begin{enumerate}[label=(\roman*)]
\item For any $t>0$,
\begin{equation}\label{eq:bernstein-tail}
\mathbb{P}\!\left(\frac{1}{m}\sum_{i=1}^m Z_i > t\right) \le \exp\!\left(-\frac{m t^2}{2V + \frac{2}{3}U t}\right).
\end{equation}
\item For any $x>0$, with probability at least $1-e^{-x}$,
\begin{equation}\label{eq:bernstein-inversion}
\frac{1}{m}\sum_{i=1}^m Z_i \le \sqrt{\frac{2Vx}{m}} + \frac{2Ux}{3m}.
\end{equation}
\end{enumerate}
\end{lemma}
\begin{proof}
Part~(i) is the standard Bernstein tail bound. For~(ii), setting the right-hand side of~\eqref{eq:bernstein-tail} to $e^{-x}$ yields the quadratic equation $m t^2 - \frac{2}{3}Uxt - 2Vx = 0$. Its unique positive root $t_0 = \frac{Ux}{3m} + \sqrt{\frac{2Vx}{m} + \frac{U^2x^2}{9m^2}}$ satisfies $t_0 \le \sqrt{\frac{2Vx}{m}} + \frac{2Ux}{3m}$ via $\sqrt{a+b}\le\sqrt{a}+\sqrt{b}$. Since the quadratic polynomial is monotonically increasing on $[t_0,\infty)$, setting $t = \sqrt{\frac{2Vx}{m}} + \frac{2Ux}{3m} \ge t_0$ satisfies the tail probability bound $\le e^{-x}$.
\end{proof}

\begin{proof}[Proof of Theorem~\ref{thm:finite-class-oracle}]
\emph{Stage 1: ERM basic inequality.}
Write $\mathcal{F}=\{\T_1,\ldots,\T_{N_{\mathcal{F}}}\}$, where
$N_{\mathcal{F}}\coloneqq|\mathcal{F}|$, and choose
$\T^*\in\mathcal{F}$ from the theorem's approximation assumption. Then
\[
r_* \coloneqq \|\T^*-\boldsymbol{f}_0\|_{L^2(P_{\X})}^2
\le Da^2.
\]
By the theorem's uniform predictor bound and the componentwise bound
$\|\boldsymbol{f}_0(\X)\|_F\le\sqrt{D}L\le\sqrt{D}A$, for every
$\T,\T'\in\mathcal{F}$,
\[
\|\T(\X)-\T'(\X)\|_F^2\le M,
\qquad
\|\T(\X)-\boldsymbol{f}_0(\X)\|_F^2\le M,
\qquad M\coloneqq4DA^2.
\]

Set $\Gamma\coloneqq\hat\T_m-\T^*$ and
$e^\ast\coloneqq\T^*-\boldsymbol{f}_0$. The ERM property and the
squared-loss expansion give
\begin{align*}
0
&\ge\frac1m\sum_{i=1}^m\left[
\|\hat\T_m(\X_i)-\Y_i\|_F^2-
\|\T^*(\X_i)-\Y_i\|_F^2\right]\\
&=\|\Gamma\|_m^2+2\langle e^\ast,\Gamma\rangle_m
-\frac2m\sum_{i=1}^m
\langle\boldsymbol{\xi}_i,\Gamma(\X_i)\rangle_F.
\end{align*}
Since $-2\langle e^\ast,\Gamma\rangle_m
\le\frac12\|\Gamma\|_m^2+2\|e^\ast\|_m^2$, this yields
\begin{equation}\label{eq:finite-erm-7}
\|\hat\T_m-\T^*\|_m^2
\le4\|\T^*-\boldsymbol{f}_0\|_m^2+
\frac{4}{m}\sum_{i=1}^m
\langle\boldsymbol{\xi}_i,
(\hat\T_m-\T^*)(\X_i)\rangle_F.
\end{equation}

\noindent\emph{Stage 2: empirical-to-population control.}
We first control the population distance from each class member to the oracle.
For $j\in[N_{\mathcal{F}}]$, set
\[
Z_i^{(j)}\coloneqq\|\T_j(\X_i)-\T^*(\X_i)\|_F^2,
\qquad
\mu_j\coloneqq\mathbb{E}Z_i^{(j)},
\qquad
\widehat\mu_j\coloneqq\frac1m\sum_{i=1}^m Z_i^{(j)}.
\]
Then
\[
0\le Z_i^{(j)}\le M,
\qquad |\mu_j-Z_i^{(j)}|\le M,
\qquad
\operatorname{Var}(Z_i^{(j)})
\le\mathbb{E}[(Z_i^{(j)})^2]\le M\mu_j.
\]
Fix $0<\delta<1$ and let $x\coloneqq\log(3N_{\mathcal{F}}/\delta)$. Applying the inverted Bernstein bound~\eqref{eq:bernstein-inversion} of Lemma~\ref{lem:bernstein} to the centered variables
$\mu_j-Z_i^{(j)}$ gives, for each $j$ with probability at least
$1-e^{-x}$,
\[
\mu_j-\widehat\mu_j
\le\sqrt{\frac{2M\mu_jx}{m}}+\frac{2Mx}{3m}.
\]
Young's inequality bounds the square-root term $\sqrt{\frac{2M\mu_jx}{m}}$ by
$\mu_j/2 + Mx/m$. Thus a union bound gives, with probability at
least $1-\delta/3$ simultaneously for all $j$,
\begin{equation}\label{eq:finite-erm-8}
\|\T_j-\T^*\|_{L^2(P_{\X})}^2
\le2\|\T_j-\T^*\|_m^2+
\frac{10M}{3m}\log\frac{3N_{\mathcal{F}}}{\delta},
\qquad j\in[N_{\mathcal{F}}].
\end{equation}
\noindent\emph{Stage 3: oracle empirical error.}
We next control the empirical error of the oracle itself. Set
\[
Z_i^\ast\coloneqq\|\T^*(\X_i)-\boldsymbol{f}_0(\X_i)\|_F^2,
\qquad \mathbb{E}Z_i^\ast=r_*.
\]
Since $0\le Z_i^\ast\le M$ and
$\operatorname{Var}(Z_i^\ast)\le Mr_*$, applying~\eqref{eq:bernstein-inversion} with $x=\log(3/\delta)$ gives, with probability at least $1-\delta/3$,
\begin{equation}\label{eq:finite-erm-9}
\|\T^*-\boldsymbol{f}_0\|_m^2
\le r_*+\sqrt{\frac{2Mr_*}{m}\log\frac3\delta} + \frac{2M}{3m}\log\frac3\delta
\le\frac{3}{2}r_* + \frac{5M}{3m}\log\frac3\delta.
\end{equation}

\noindent\emph{Stage 4: noise multiplier.}
Finally, we control the noise multiplier uniformly over the finite class. For
$\Gamma_j\coloneqq\T_j-\T^*$, conditional independence and
\eqref{eq:noise-cond} give, for every $t\in\mathbb{R}$,
\[
\mathbb{E}\!\left[\exp\!\left(
\frac{t}{m}\sum_{i=1}^m
\langle\boldsymbol{\xi}_i,\Gamma_j(\X_i)\rangle_F\right)
\Bigm|\X_1,\ldots,\X_m\right]
\le\exp\!\left(\frac{\sigma^2t^2}{2m}
\|\Gamma_j\|_m^2\right).
\]
Chernoff's bound therefore gives
\[
\mathbb{P}\!\left(
\frac1m\sum_{i=1}^m
\langle\boldsymbol{\xi}_i,\Gamma_j(\X_i)\rangle_F
>\sigma\sqrt{\frac{2x}{m}}\,\|\Gamma_j\|_m
\Bigm|\X_1,\ldots,\X_m\right)\le e^{-x}.
\]
A union bound over $j$ gives, with conditional probability at least
$1-\delta/3$,
\begin{equation}\label{eq:finite-erm-10}
\frac1m\sum_{i=1}^m
\langle\boldsymbol{\xi}_i,(\T_j-\T^*)(\X_i)\rangle_F
\le\sigma\sqrt{\frac{2}{m}\log\frac{3N_{\mathcal{F}}}{\delta}}\,
\|\T_j-\T^*\|_m,\qquad j\in[N_{\mathcal{F}}].
\end{equation}
This event holds simultaneously for every $\T_j\in\mathcal{F}$, so it
may be evaluated at the data-dependent $\hat\T_m$. Its conditional
probability bound is independent of the covariates, and the tower
property gives the same unconditional bound.

\noindent\emph{Stage 5: combination and integration.}
On the intersection of these three events, insert \eqref{eq:finite-erm-10} with
$\T_j=\hat\T_m$ into \eqref{eq:finite-erm-7} and use $2uv\le u^2/2+2v^2$. With $x=\log(3N_{\mathcal F}/\delta)$, this yields
\begin{equation}\label{eq:finite-erm-11}
\|\hat\T_m-\T^*\|_m^2
\le8\|\T^*-\boldsymbol{f}_0\|_m^2+
\frac{32\sigma^2x}{m}.
\end{equation}
Applying \eqref{eq:finite-erm-8} to $\hat\T_m$ and combining \eqref{eq:finite-erm-11} with \eqref{eq:finite-erm-9} gives
\begin{align*}
\|\hat\T_m-\T^*\|_{L^2(P_{\X})}^2
&\le2\|\hat\T_m-\T^*\|_m^2+\frac{10Mx}{3m} \\
&\le16\|\T^*-\boldsymbol{f}_0\|_m^2
+\frac{64\sigma^2x}{m}+\frac{10Mx}{3m} \\
&\le24r_*+\frac{(64\sigma^2+30M)x}{m},
\end{align*}
where the last line uses $\log(3/\delta)\le x$.
As a result,
\begin{align*}
\|\hat\T_m-\boldsymbol{f}_0\|_{L^2(P_{\X})}^2
&\le2\|\hat\T_m-\T^*\|_{L^2(P_{\X})}^2+2r_* \\
&\le50r_*+\frac{(128\sigma^2+60M)x}{m} \\
&\le50Da^2+(128\sigma^2+240DA^2)
\frac{\log(3N_{\mathcal F}/\delta)}{m},
\end{align*}
where $r_*\le Da^2$ and $M=4DA^2$. Thus
\begin{equation}\label{eq:finite-erm-12}
\|\hat\T_m-\boldsymbol{f}_0\|_{L^2(P_{\X})}^2
\le50Da^2+(128\sigma^2+240DA^2)
\frac{\log(3N_{\mathcal F}/\delta)}{m}
\end{equation}
with probability at least $1-\delta$. Let
\[
\begin{aligned}
\mathcal{R}&\coloneqq\|\hat\T_m-\boldsymbol{f}_0\|_{L^2(P_{\X})}^2,\\
U_0&\coloneqq50Da^2+(128\sigma^2+240DA^2)\frac{\log(3N_{\mathcal F})}{m},\\
V_0&\coloneqq\frac{128\sigma^2+240DA^2}{m}.
\end{aligned}
\]
Taking $\delta=e^{-t}$ in \eqref{eq:finite-erm-12} shows that
$\mathbb{P}(\mathcal{R}>U_0+V_0t)\le e^{-t}$ for $t>0$.

The tail bound can now be integrated to obtain the expectation bound:
\[
\mathbb{E}\mathcal{R}
\le U_0+\int_0^\infty\mathbb{P}(\mathcal{R}>U_0+s)\,ds
\le U_0+V_0
\]
which is the stated expectation bound because $N_{\mathcal F}=|\mathcal F|$.
\end{proof}

\end{document}